# An FTTE–LGBM–RL Model for Irregular Electricity Price Forecasting

Wei Lu [1], Yuming Li [2], Jay Wang [1]*, Tek Tjing Lie [1], Siwen Xiao [3]

[1] School of Engineering, Computer & Mathematical Sciences, Auckland University of Technology (AUT), Auckland, 1010, New Zealand

[2] Business School, Management, Technology & Organisation, Auckland University of Technology (AUT), Auckland, 1010, New Zealand

[3] College of Mechanical and Electrical Engineering, Hunan University of Science and Technology, Xiangtan, 411201, China

Corresponding Author: Dr. Jay Wang. Email: Jay.Wang@aut.ac.nz

**Abstract:**

Accurate electricity price forecasting supports operational and trading decisions for electricity market participants. Irregular electricity prices are characterized by weak periodicity, strong stochastic fluctuations, and sudden price spikes, making accurate and reliable forecasting challenging. This study aims to improve the forecasting accuracy of irregular electricity prices by enhancing feature representation and prediction error correction. The study hypothesizes that information across different feature layers is complementary, and that appropriate feature fusion and weighting, combined with residual correction of initial prediction errors, can improve forecasting performance. The model was constructed integrating a FTTE[①], a LGBM[②], and a RL[③] component to learn representations, generate base forecasts, and adjust forecast errors, respectively. Experiments were conducted to evaluate feature layer selection and fusion, feature weighting, and various residual correction methods. The results indicate that among the tested configurations, weights of 3 and 6 yielded the best performance for electricity price and demand forecasting, respectively. Compared to initial price forecasts incorporating demand information, linear residual correction reduced MSE, RMSE, and MAE by approximately 4.03%, 2.03%, and 16.36%, respectively, while increasing $R^2$ by about 1.24%. The findings demonstrate that, on the evaluated data, the FTTE–LGBM framework with linear residual correction reduced selected forecasting errors for irregular electricity prices.

□: The Feature Tokenizer Transformer-based Extractor (FTTE) learns latent representations from the input data.

□: Light Gradient Boosting Machine (LGBM) is a tree-based gradient boosting framework.

③: Residual learning (RL) is an error correction approach.

## Nomenclature

| Symbol | |
| --- | --- |
| $A$ | First submatrix obtained by splitting the first feed-forward layer output |
| $B$ | Second submatrix obtained by splitting the first feed-forward layer output |
| $b$ | Trainable projection bias vector |
| $c$ | Additive residual correction parameter |
| $\mathrm{C}$ | Cumulative distribution function of Student’s t-distribution |
| $d$ | Token embedding dimension; key dimension when indexed by k |
| $e$ | Trainable classification token vector |
| $F$ | LGBM ensemble prediction function; initial prediction when indexed by 0 |
| $\mathrm{F}$ | Set of admissible regression tree functions |
| $f$ | Prediction function of a regression tree or the Transformer state model |
| $H$ | Number of attention heads |
| $\mathrm{h}$ | Token representation vector |
| $J$ | Number of leaves in a regression tree |
| $K$ | Key matrix |
| $k$ | Multiplicative residual correction coefficient |
| $L$ | Input window length |
| $\mathrm{L}$ | Model training loss or optimization objective |
| $M$ | Number of regression trees |
| $N$ | Number of samples; number of Transformer modules when indexed by T |
| $n$ | Number of input features when indexed by f |
| $p$ | Statistical p-value or predicted state probability, depending on the subscript |
| $Q$ | Query matrix |
| $q$ | Electricity price quartile or classification threshold |
| $r$ | Prediction residual |
| $R$ | Machine-learning residual prediction function; $R^2$ denotes the coefficient of determination |

| Symbol | |
| --- | --- |
| $s$ | Binary electricity price state |
| $T$ | Token representation matrix |
| $t$ | Time index; correlation test statistic when indexed by P or S |
| $U$ | Intermediate representation after the attention residual connection |
| $\mathrm{U}$ | Uniform probability distribution |
| $u$ | Residual-model input feature vector |
| $V$ | Value matrix |
| $v$ | First variable in correlation analysis |
| $W$ | Trainable projection weight matrix |
| $w$ | Historical state window length |
| $x$ | Normalized input feature window or model feature vector |
| $y$ | Target value representing electricity price or demand; electricity price in residual correction |
| $z$ | Second variable in correlation analysis |
| **Greek symbols** | |
| $\alpha$ | XGBoost regularization coefficient for the number of leaves |
| $\beta$ | Trainable shift parameter in layer normalization |
| $\gamma$ | Trainable scale parameter in layer normalization |
| $\epsilon$ | Small positive constant for numerical stability |
| $\eta$ | Learning rate |
| $\theta$ | Parameter set of the residual prediction model |
| $\kappa$ | Non-negative coefficient used to determine the IQR thresholds |
| $\lambda$ | XGBoost regularization coefficient for squared leaf outputs |
| $\mu$ | Mean of a token representation across the embedding dimension |
| $\xi$ | Temporary scalar prediction argument used in loss differentiation |
| $\rho$ | Correlation coefficient |
| $\sigma$ | Standard deviation across the embedding dimension; $\sigma^2$ denotes the variance |
| $\tau$ | Probability threshold for state classification |
| $\omega$ | Regression tree leaf output value |

| Symbol | |
|---|---|
| **Abbreviations** | |
| CatBoost | Categorical Boosting |
| CLS | Classification Token |
| FFN | Feed-Forward Network |
| FTTE | Feature Tokenizer Transformer-based Extractor |
| IQR | Interquartile Range |
| LayerNorm | Layer Normalization |
| LGBM | Light Gradient Boosting Machine |
| MAE | Mean Absolute Error |
| MHSA | Multi-Head Self-Attention |
| MPE | Mean Percentage Error |
| MSE | Mean Squared Error |
| ReGLU | Rectified Gated Linear Unit |
| ReLU | Rectified Linear Unit |
| RL | Residual Learning |
| RMSE | Root Mean Squared Error |
| XGBoost | Extreme Gradient Boosting |
| **Subscripts** | |
| $c$ | Correlation-analysis sample set |
| CB | CatBoost-related quantity |
| CLS | Classification token |
| const | Constant residual correction |
| $e$ | Evaluation sample set |
| $f$ | Input features in $n_{\mathrm{f}}$ |
| final | Final prediction after residual correction |
| $H$ | Final attention head |
| $i$ | Sample or observation index |
| $j$ | Vector component, regression tree, or leaf index |
| $k$ | Key dimension in $d_k$ |
| $l$ | Transformer module index |

| Symbol | |
| --- | --- |
| lin | Linear residual correction |
| low | Lower electricity price threshold |
| $m$ | Boosting iteration or regression tree index |
| $m$-1 | Preceding boosting iteration |
| $M$ | Final LGBM boosting iteration |
| max | Maximum training target value |
| min | Minimum training target value |
| $O$ | Attention output projection |
| $P$ | Pearson correlation or its associated statistical test |
| proj | Input linear projection |
| prop | Proportional residual correction |
| $r$ | Residual-model training sample set |
| RF | Random forest-related quantity |
| $S$ | Spearman correlation or its associated statistical test |
| $s$ | Electricity price state |
| $\hat{s}_t$ | Predicted price state used to select correction parameters |
| $t$ | Time index; Student’s t-distribution when used in □ |
| $t$-1 | Previous time step |
| $t$-$w$ | First time step in the historical state window |
| $T$ | Transformer module count in $N_{\mathrm{T}}$ |
| up | Upper electricity price threshold |
| XGB | XGBoost-related quantity |
| $\theta$ | Parameterization of the residual prediction function |
| $N_c$-2 | Degrees of freedom of Student’s t-distribution |
| $\xi$ | Evaluation point of the loss derivative |
| **Superscripts** | |
| (0) | Initial token matrix after insertion of the classification token |
| ($l$) | Representation at Transformer module l |
| ($l$-1) | Representation from the preceding Transformer module |
| ($N_{\mathrm{T}}$) | Representation from the final Transformer module |
| Symbol | |
| $(m)$ | Quantity at boosting iteration m |
| $(m\text{-}1)$ | Quantity at the preceding boosting iteration |
| CB | CatBoost regression tree |
| RF | Random forest regression tree |
| rank | Rank-transformed observation or its mean |
| □ | Matrix transpose |
| 2 | Squared quantity; variance in $σ^2$; coefficient of determination in $R^2$ |
| ***Accents*** | |
| $\hat{x}$ | Hat: predicted or estimated quantity; x is an illustrative variable |
| $\tilde{x}$ | Tilde: normalized quantity; x is an illustrative variable |
| $\overline{x}$ | Overbar: sample mean; x is an illustrative variable |

# 1 Introduction

Accurate electricity price forecasting is important for decision-making by energy companies, which plays a crucial role in market trading strategies, operational scheduling, and risk management [1]. However, the development of renewable energy has fundamentally altered the characteristics of electricity prices, which causes electricity prices to exhibit increasing nonlinearity and irregularity[2]. When renewable energy penetration exceeds a certain threshold, price spikes and extreme volatility increase significantly [3]. For instance, the intermittency of wind and solar power introduces substantial uncertainty into price dynamics, which can reduce the accuracy of models that rely on stable historical patterns [4]. Consequently, these changing characteristics result in electricity price patterns that are increasingly complex, non-stationary, and irregular. There is an urgent need for more advanced forecasting methods capable of capturing the evolving, irregular nature of electricity prices .

Electricity spot prices exhibit distinct irregular fluctuation characteristics, which include price spikes, sharp drops, jumps, and negative prices [5]. Price spikes typically reflect supply scarcity, surges in demand, or strained system conditions, which may signal a transition from normal market conditions to a state of scarcity [6, 7]. Sharp price drops and negative prices are often associated with conditions that include low demand, high renewable generation, insufficient flexibility in conventional generation, transmission congestion, and market institutional arrangements [8, 9]. Consequently, these irregular fluctuations can convey information about supply–demand balance, system flexibility, and market conditions.

Traditional electricity price forecasting methods typically rely on stable time dependencies and regular cyclical patterns in historical prices [10]. Although these models are capable of capturing normal daily, weekly, and seasonal dynamics. However, its predictive performance may decline when there are sudden price changes, spikes, sharp drops, or shifts in the price structure [10, 11]. To improve prediction accuracy, existing studies typically apply preprocessing techniques prior to model estimation, such as outlier detection, filtering, smoothing, and variance-stabilizing transformations.[12, 13]. However, a research gap includes how to model irregular price dynamics while preserving meaningful extreme events, rather than relying on preprocessing to reduce their influence.

This study aims to construct a feature tokenizer transformer-based extractor (FTTE) and light gradient boosting machine (LGBM) model for forecasting irregular electricity prices and improve the reliability of electricity price forecasting in complex markets. The remainder of this paper is organized as follows. Section 2 includes the literature review on electricity price forecasting methods and relevant studies. Section 3 presents the proposed methodology to address the challenges of irregular electricity price forecasting. Section 4 presents the result of proposed model and optimization. Section 5 summarizes the main findings and discusses the limitations and directions for future research.

## 2 Literature review

Advances in the field of time-series forecasting have provided a methodological foundation for constructing dynamic models of electricity prices. While the application of deep learning methods has enhanced the capacity to represent temporal dependencies, computational efficiency and the reliability of evaluations remain critical considerations [14]. Despite significant progress, learning effective features and maintaining predictive performance under distribution shifts remain important challenges [15]. In light of these challenges, this section explores how existing methods handle irregular electricity price data, process input information for forecasting, extract intrinsic features, and correct prediction errors.

Existing research addresses the issue of irregular electricity prices by characterizing anomalous market behavior or by adjusting the information used for forecasting, as shown in Table 1. Zhang et al. [16] combined synthetic oversampling of scarce price spikes with frequency analysis to model normal electricity prices. Bottieau et al. [17] proposed an interpretable Transformer incorporating variable selection and temporal attention to generate probabilistic forecasts of real time electricity prices exhibiting regime switching. Loizidis et al. [18] integrated probabilistic neural network classification, extreme learning machines, and bootstrap resampling to forecast negative electricity prices for the following day. Yi et al. [19] combined features informed by grid physics, outlier correction and labelling, and stacked learning with temporal adaptation to forecast real time electricity prices across different horizons. The distinction between these methods lies in whether anomalous observations are explicitly modeled or corrected prior to making predictions, making input treatment an important consideration when evaluating irregular electricity price forecasts.

Table 1. Summary of the reviewed studies

| Author | Irregular data | Denosing | Extracted internal feature | Optimisation | Application |
| --- | --- | --- | --- | --- | --- |
| Zhang et al. [16] | ✓ | ✓ | ✓ | ✓ | Electricity prices |
| Bottieau et al. [17] | ✓ | × | ✓ | × | Electricity prices |
| Loizidis et al. [18] | ✓ | × | × | ✓ | Negative electricity prices |
| Yi et al. [19] | ✓ | ✓ | ✓ | ✓ | Electricity prices |
| Cerasa and Zani [20] | ✓ | ✓ | × | × | Electricity prices |
| Xiong and Qing [21] | ✓ | ✓ | ✓ | ✓ | Electricity prices |
| Fan et al. [22] | ✓ | ✓ | ✓ | × | Electricity prices |
| Zhu et al. [23] | ✓ | ✓ | ✓ | × | Stock indices |
| Ghimire et al. [24] | ✓ | ✓ | ✓ | ✓ | Electricity prices |
| Xu et al. [25] | ✓ | ✓ | ✓ | ✓ | Electricity prices |
| Ghimire et al. [26] | ✓ | ✓ | ✓ | ✓ | Electricity prices |
| Tang et al. [27] | ✓ | × | ✓ | × | Power loads |
| Laouafi et al. [28] | ✓ | ✓ | ✓ | ✓ | Electricity load |
| Xie et al. [29] | ✓ | × | × | ✓ | Electricity load |
| Liu [30] | ✓ | ✓ | ✓ | ✓ | Electricity load |
| Ye et al. [31] | ✓ | ✓ | ✓ | ✓ | Wind power |

Input processing requires closer examination of how filtering and reconstruction change the information available to forecasting models. Cerasa and Zani [20] used robust regression within rolling windows to identify extreme electricity prices and apply them in forecasting inputs. Xiong and Qing [21] integrated denoising and reconstruction through variational mode decomposition with adaptive feature selection based on copulas and a long short term memory predictor. Fan et al. [22] combined decomposition, denoising, and reconstruction with ReliefF feature selection, bidirectional long short term memory and temporal convolutional networks, and a loss function accounting for outliers in the time and frequency domains. In stock index forecasting, Zhu et al. [23] combined complete ensemble empirical mode decomposition with adaptive noise and Savitzky-Golay filtering before convolutional and long short term memory modelling. Where extreme observations contain relevant information, such processing should be evaluated not only by forecasting accuracy but also by the information retained for subsequent feature learning.

The retained information must be represented in a form that enables the predictor to learn relevant temporal and nonlinear relationships. Ghimire et al. [24] combined maximum overlap discrete wavelet preprocessing with convolutional feature extraction and a random vector functional link network to predict electricity prices at intervals of 30 minutes. Xu et al. [25] supplied components obtained through variational mode decomposition to a long short term memory network incorporating attention to model electricity price patterns at different temporal scales. Ghimire et al. [26] integrated variational mode decomposition and empirical wavelet transform with multiresolution convolution and bidirectional long short term memory networks to combine multiscale representations with temporal learning. In power load forecasting, Tang et al. [27] represented reconstructed trajectories as images and combined a Transformer encoder with convolutional neural networks operating in two dimensions to capture global and local patterns. These studies illustrate different combinations of constructed and learned representations, but the resulting forecasts may still contain systematic errors that warrant examination through a separate correction stage.

Forecast errors can also be modelled in a separate correction stage after the initial predictor has generated its outputs, rather than relying only on model configuration. Laouafi et al. [28] developed an adaptive ensemble of support vector regression models and subsequently corrected its short term load forecasts using a modified Gaussian function. Xie et al. [29] refined initial machine learning forecasts of electricity load through two correction stages comprising bias calibration and error propagation adjustment. Liu et al. [30] refined neural network forecasts of electricity load using weighted linear error correction, with the correction parameters tuned through an improved optimization algorithm. Ye et al. [31] refined wind power ensemble forecasts through daily rolling error correction incorporating segmentation, correlation analysis, and quantile regression. The contribution of such correction must therefore be assessed together with the initial predictor and its input treatment, linking prediction refinement to the preceding choices about information preservation and feature extraction.

The central challenge in forecasting irregular electricity prices is not simply to suppress fluctuations, but to distinguish and learn from the market information they contain. Abrupt spikes, sharp declines, and negative prices can reflect genuine changes in market conditions, so treating these observations as noise risks discarding information relevant to prediction. Preserving such observations must therefore be accompanied by internal feature extraction that makes their complex relationships accessible to the forecasting model. Nevertheless, feature extraction alone cannot eliminate prediction errors, motivating subsequent residual correction to address discrepancies that remain after initial modelling. This study therefore brings information preservation, internal feature learning, and residual correction into a unified framework, with the aim of improving forecasts of irregular electricity prices without removing the price behaviour that the model is intended to predict.

# 3 Methodology

Section 3 describes the datasets, preliminary case comparisons, proposed model (as shown in Figure 1), and evaluation metrics.

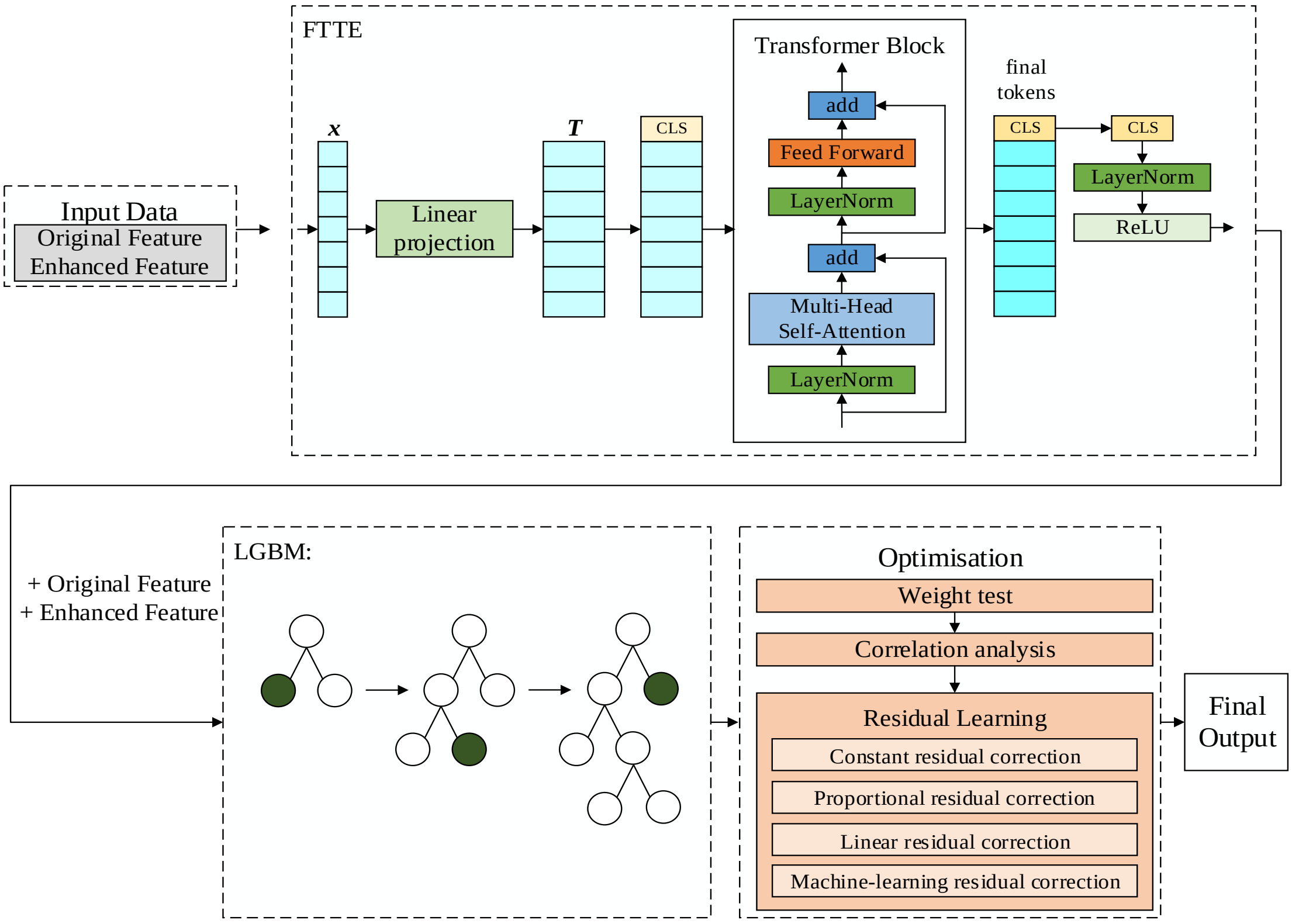

Figure 1. The proposed model

## 3.1 Dataset Description

Raw data include the weather data [32] and energy data [33]. The weather data include 2-metre temperature, apparent temperature, 2-metre relative humidity, precipitation, cloud cover, wind speed at 10 meters and 100 meters, sunshine duration, shortwave radiation, and direct radiation. Energy data includes forecasted prices, forecasted demand, forecasted solar and wind energy, actual prices, and actual demand.

## 3.2 Case 1 vs Case 2

This section introduces and analyzes the experimental results of Case 1 and Case 2, with particular emphasis on the model’s prediction performance under regular and irregular price patterns. Data 1 covers a 6-day period, from 12:00 p.m. on February 26, 2023, to 11:00 a.m. on March 4, 2023, and exhibits relatively regular price patterns. Data 2 covers a 30-day period, from 12:00 p.m. on February 2, 2023, to 11:00 a.m. on March 4, 2023, and exhibits relatively irregular price patterns. Observations are recorded hourly. Parameters of Case 1 and Case 2 are listed in Table 2. Other parameters about FTTE and LGBM are listed in Table 3 and Table 4. The overall price and demand from data 1 and data 2 are showed in Figure 2.

Table 2. Parameters of Case 1 and Case 2

| Case | The input of FTTE | The input of LGBM | data | Ratio |
| --- | --- | --- | --- | --- |
| 1-1 | original feature | extracted feature | 1 | Training: Test=8:2 |
| 1-2 | | | | Training: Validation: Test=8:1:1 |
| 2-1 | original feature | extracted feature | 2 | Training: Test=8:2 |
| 2-2 | | | | Training: Validation: Test=8:1:1 |

Table 3. Parameter settings of the FTTE

| Parameter | Value |
| --- | --- |
| Model dimension | 48 |
| Number of encoder layers | 3 |
| Number of attention heads | 4 |
| Feed-forward hidden dimension | 64 |
| Attention dropout | 0.1 |
| Feed-forward dropout | 0.1 |
| Feed-forward activation function | ReGLU |
| Output dimension | 2 (price, demand) |
| Learning rate | 1e-3 |
| Number of epochs | 150 |
| Batch size | 64 |
| Weight decay | 1e-5 |
| Optimizer | AdamW |
| Loss function | MSE |
| Early stopping patience | 15 |
| Train/Test split ratio | 0.8 / 0.2 |

Table.4. Parameter settings of the LGBM

| Parameter | Value |
| --- | --- |
| Number of trees | 800 |
| Learning rate | 0.03 |
| Number of leaves | 40 |
| Row subsampling ratio | 0.8 |
| Column subsampling ratio | 0.9 |
| Number of parallel threads | -1 |

Figure 2 illustrates the changes in overall price and demand in data 1 and data 2. The prices in data 1 exhibit relatively pronounced cyclical fluctuations, oscillating generally within a range of positive and negative values (in Figure 2(a)). The demand curve also displays a strong pattern, characterized by cyclical peaks and troughs (in Figure 2(b)). By contrast, the price fluctuations in data 2 are more irregular, though the overall level is largely concentrated within a narrow range and exhibits very pronounced local peaks (in Figure 2(c)). The changes in demand in data 2 are similarly complex and exhibit multiple distinct peaks against a background of overall fluctuation (in Figure 2(d)), which indicates that this dataset possesses greater randomness and non-stationarity.

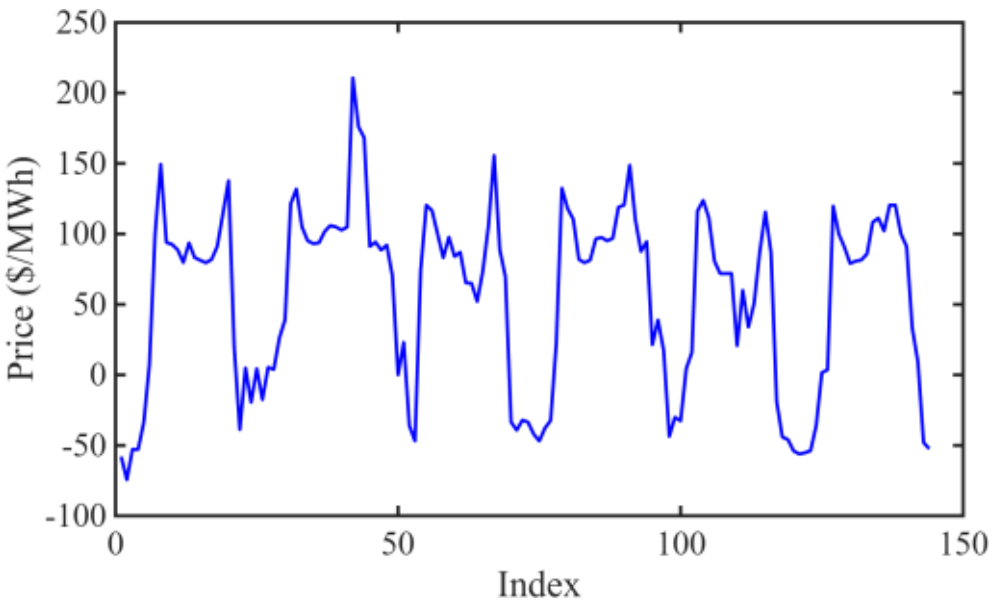

(a) the overall price from data 1

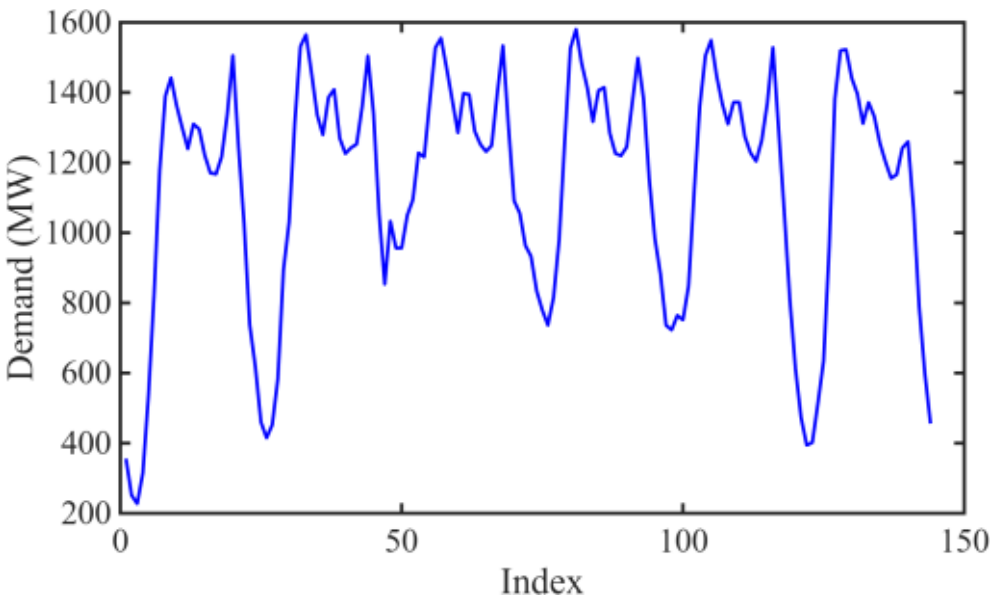

(b) the overall demand from data 1

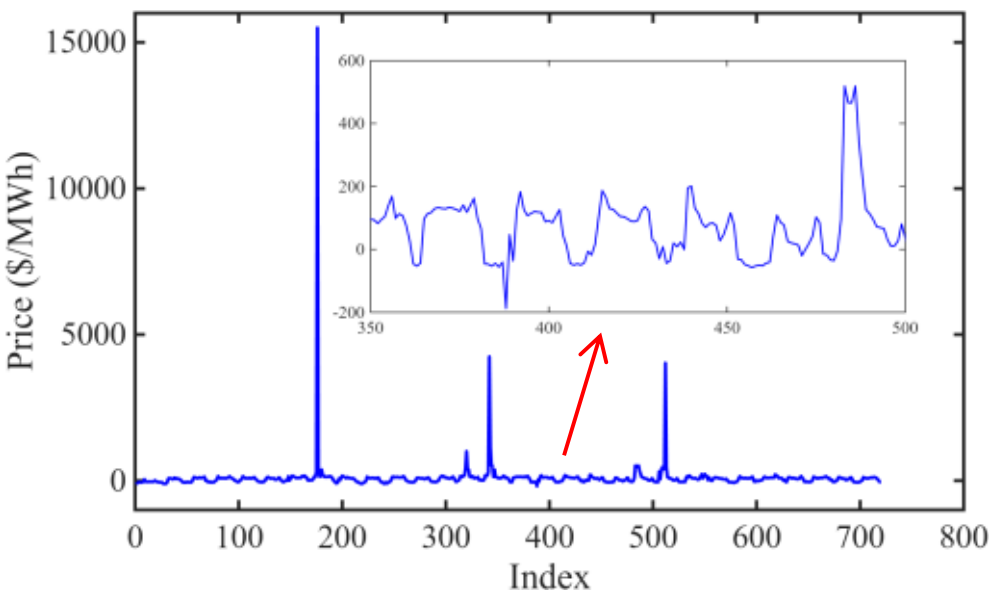

(c) the overall price from data 2

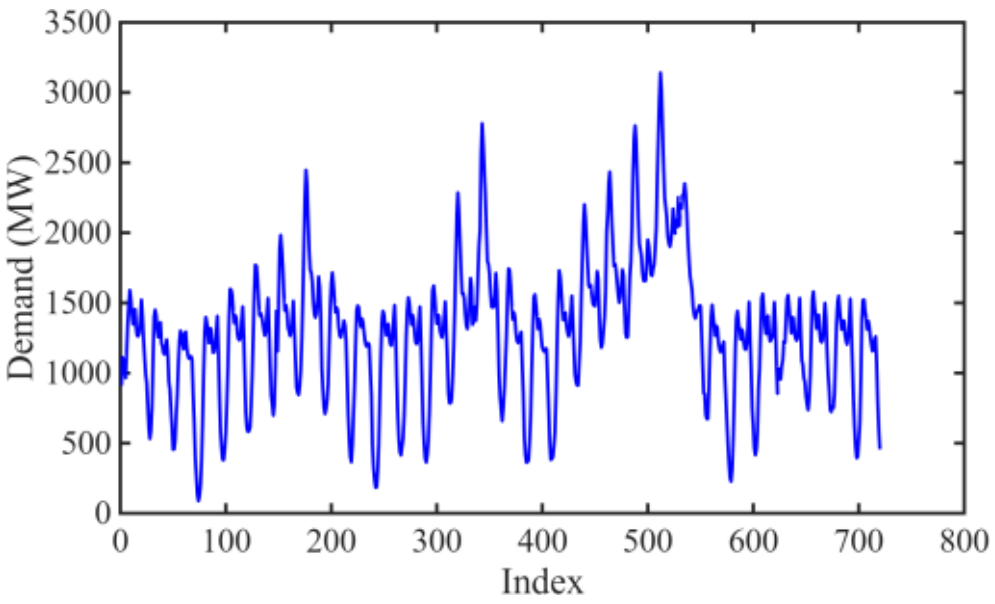

(d) the overall demand from data 2

Figure 2. The overall price and demand from data 1 and data 2

Figure 3 compares the model’s predictive performance using both regular and irregular electricity price data. For Data 1, which exhibits relatively regular fluctuations, the prediction curves for Case 1-1 and Case 1-2 generally follow the overall trend of the actual electricity prices and reflect the transition between positive and negative prices. However, deviations are still evident at local peaks and points of rapid change. In contrast, for Data 2, which exhibits relatively irregular fluctuations, Case 2-1 showed significant deviations from actual values in the form of spikes and negative fluctuations. The test set predictions for Case 2-2 consistently fell short of the actual electricity prices. Overall, the model’s prediction curves show a high degree of alignment with regular electricity price data but exhibit limitations in capturing the amplitude and dynamics of irregular fluctuations

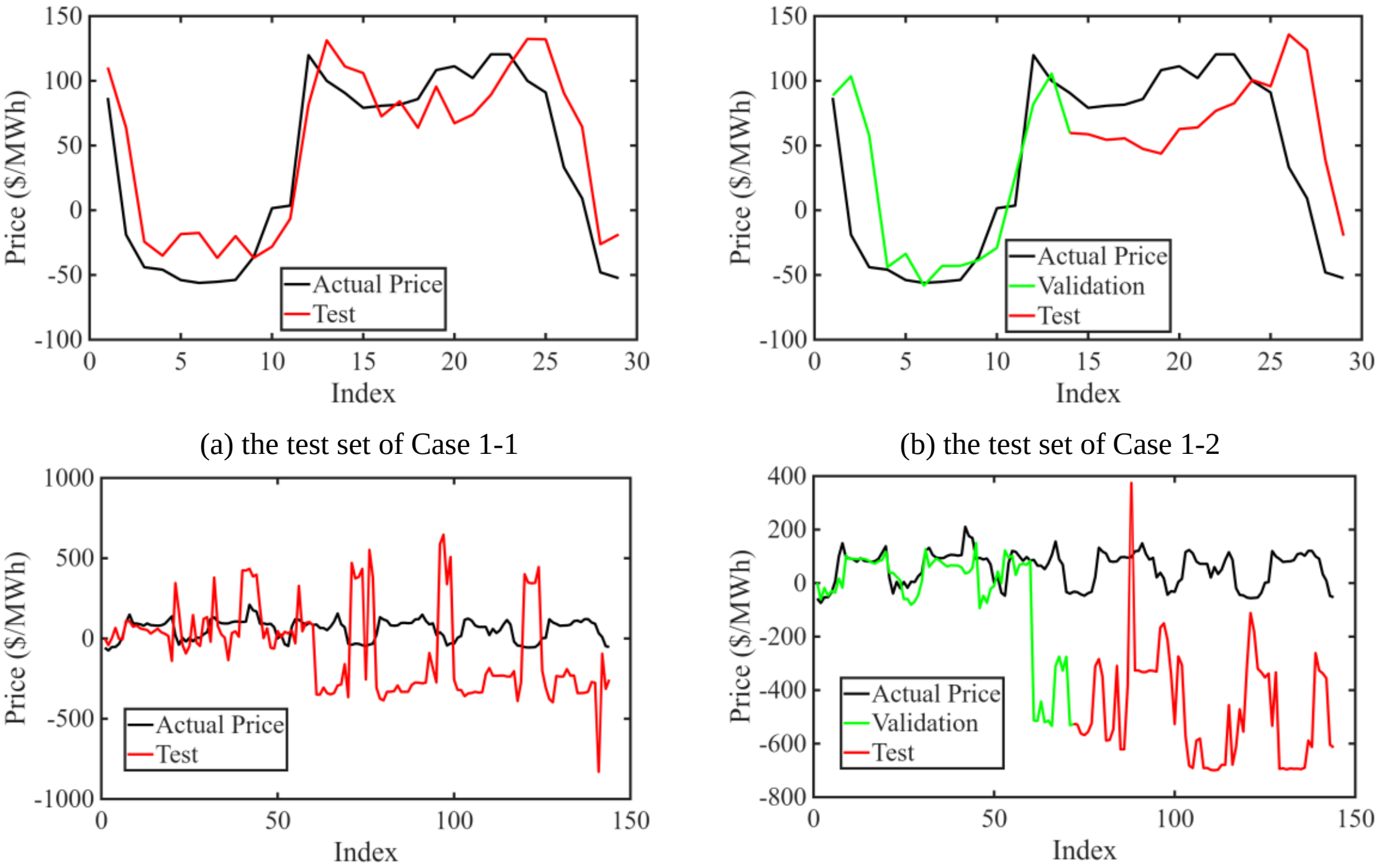

(a) the test set of Case 1-1

(b) the test set of Case 1-2

(c) the test set of Case 2-1

(d) the test set of Case 2-2

Figure 3. The result of price in Case 1 and Case 2

Figure 4 illustrates the electricity demand forecast results for different cases. The forecast curve for Case 1 reproduces the downward and upward trends in demand, but there are issues such as overestimation of trough values, underestimation of peak values, and an insufficient decline at the end of the curve. Case 2-1 still reflects the recurring peak-trough structure, but there is a noticeable overestimation of peak values in the latter stages. The test set forecast for Case 2-2 was higher than actual demand and failed to adequately reproduce the depth of the trough. In conjunction with **Error! Unknown switch argument.**, the forecast curves track regular changes relatively well, which deviations are more pronounced in periods of complex variation.

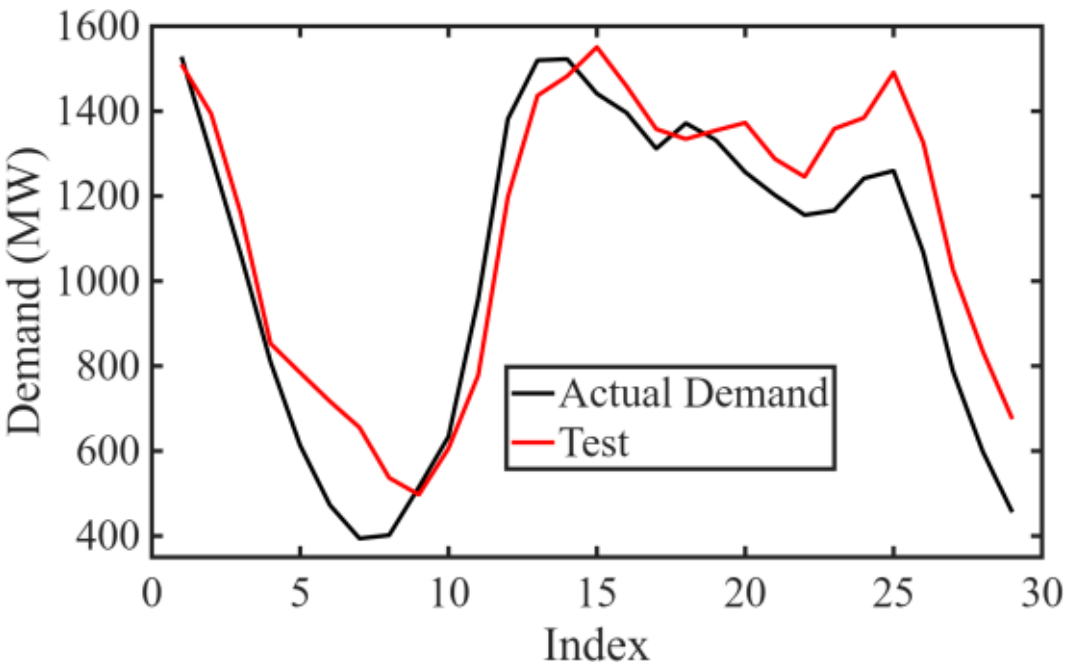

(a) the test set of Case 1-1

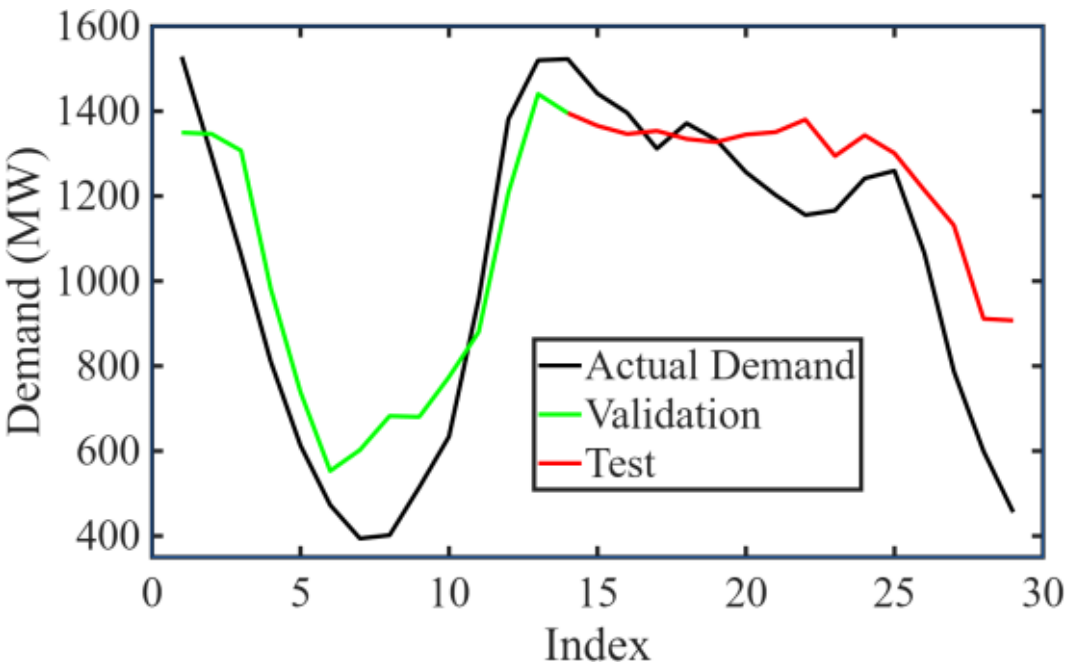

(b) the test set of Case 1-2

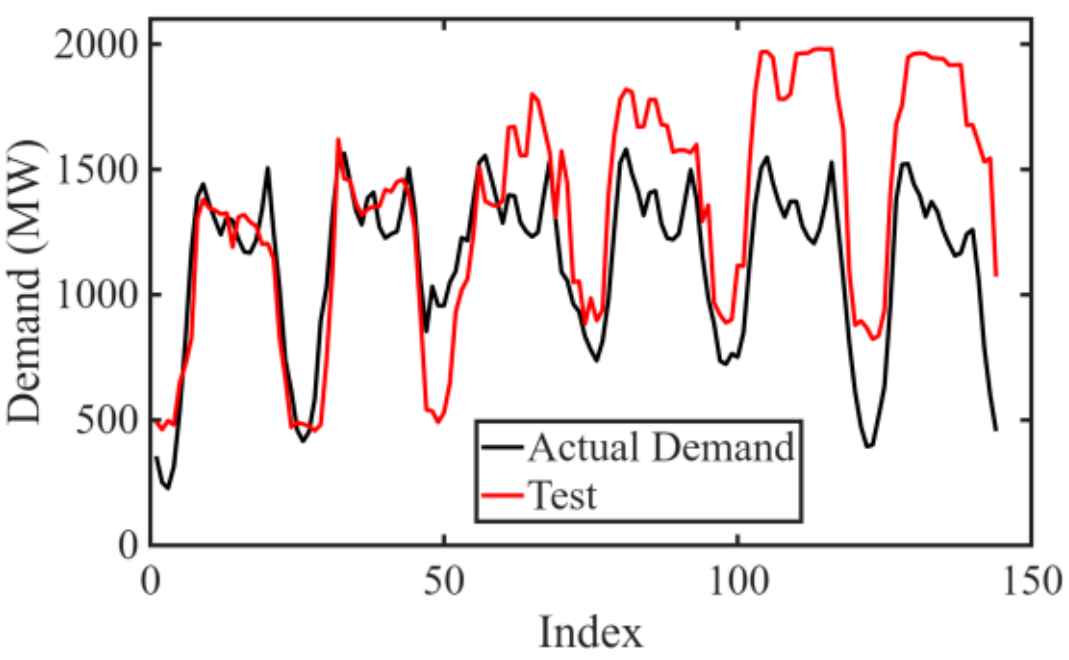

(c) the test set of Case 2-1

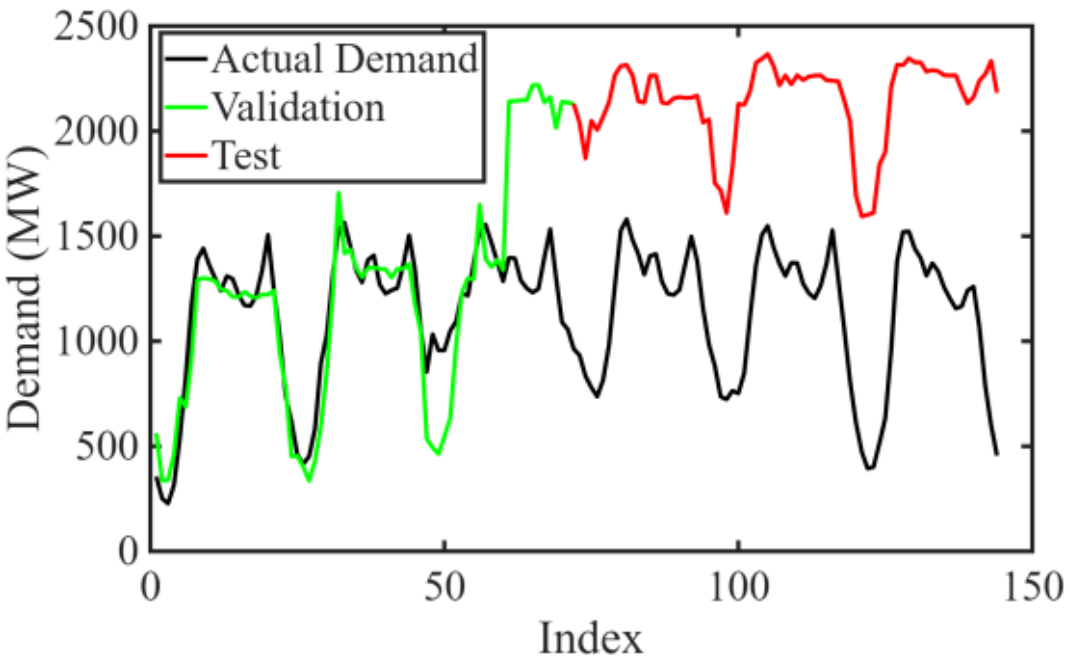

(d) the test set of Case 2-2

Figure 4. The result of demand in Case 1 and Case 2

## 3.3 Proposed model

The proposed framework consists of feature construction, an FTTE-LGBM forecasting backbone, and an optimisation/correction stage.

### 3.3.1 Feature layer

Case 3 investigates how feature selection and fusion affect prediction performance. The experiments use Data 3, which covers a randomly selected 33-day period from 00:00. August 6 to September 7, 2025, and exhibit irregular electricity price patterns (in **Error! Reference source not found.**). The original data is recorded at 60-minute intervals. They are then interpolated to 30-minute intervals, which gives 48 data points per day. Eight configurations are designed by varying the inputs to FTTE and LGBM. These configurations compare extracted features alone with their combination with weather data, original features, or enhanced features. The input configurations for all eight cases are listed in Table 5.

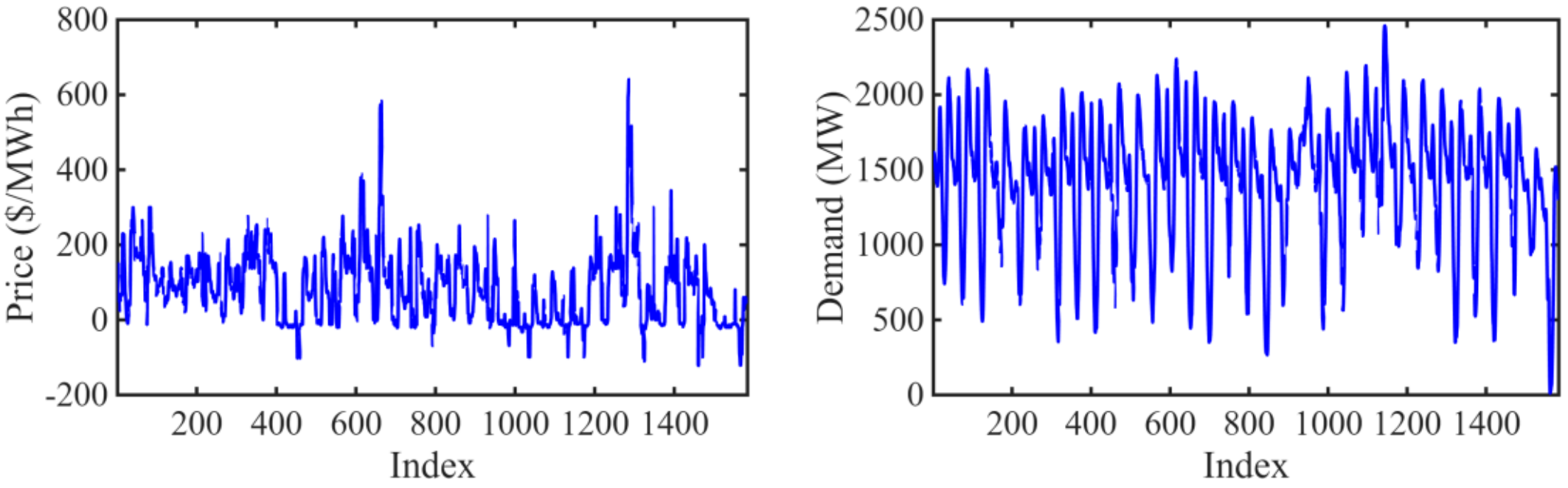

(a)Price

(b)Demand

Figure 5. Data 3

Table 5. Parameters of Case 3

| Case | The input of FTTE | The input of LGBM |
| --- | --- | --- |
| 3-1 | weather data | extracted feature |
| 3-2 | weather data | weather data, extracted feature |
| 3-3 | original feature(without closest price and demand) | extracted feature |
| 3-4 | original feature(without closest price and demand) | original feature(without closest price and demand), extracted feature |
| 3-5 | original feature | extracted feature |
| 3-6 | original feature | original feature, extracted feature |
| 3-7 | original feature, enhanced feature | extracted feature |
| 3-8 | original feature, enhanced feature | original feature, enhanced feature, extracted feature |

Original features include time information, weather data, AEMO data, mean forecast values, and closest forecast values. Enhanced features include lagged values, rolling statistics, cyclical encodings, interaction terms, and recent-window statistics. Extracted features are internal representations learned by FTTE. The detailed meaning of each feature is shown in Table 6.

Table 6. Description of model features

| Parameter | Feature type | Description |
| --- | --- | --- |
| Original features | Time | The time variable is the numerical timestamp associated with each observation. |
| | Weather data | The meteorological variables include air temperature at 2 m, apparent temperature, relative humidity at 2 m, precipitation, cloud cover, wind speeds at 10 m and 100 m, sunshine duration, shortwave radiation, and direct radiation. |
| | Australian Energy Market Operator (AEMO) data | AEMO data, which obtained from AEMO, includes forecasts for wind energy, solar energy, electricity prices, and demand for the 32 most recent time points. |
| | Mean forecast | These features include the mean values of the electricity price and |
| | values | demand forecasts provided by AEMO. |
| | Closest forecast values | These features include the electricity price and demand forecasts provided by AEMO that are closest to their corresponding actual values. |
| Enhanced features | Lagged values | The lagged features comprise historical electricity price and demand observations at lags of 1, 3, and 6 sampling periods. |
| | Rolling statistics | The rolling statistics include the arithmetic means of electricity price and demand over the preceding 6, 12, and 24 sampling periods. |
| | Cyclical encodings | These indicators are calculated by applying modulo operations with divisors of 24, 7, and 30 to the numerical time variable. |
| | Interaction terms | The interaction feature is calculated as the product of the electricity price and demand observed in the preceding sampling period. |
| | Recent-window statistics | These statistics comprise the arithmetic means and sample standard deviations of electricity price and demand over the preceding 24 sampling periods. |
| Extracted features | Internal feature | The features are extracted using FTTE. |

### 3.3.2 Backbone Model

The forecasting backbone comprises FTTE for representation learning and LGBM for regression.

#### 3.3.2.1 FTTE

The Feature Tokenizer Transformer-based Extractor (FTTE) includes a linear projection, a Transformer module with multi-head self-attention and a feed-forward network, a learnable [CLS] token for sequence-level representation, layer normalization, and rectified linear unit (ReLU) activation.

The original features are combined with the enhanced features. After normalization, they form an input window $x \square \mathrm{R}^{L \times n_{\mathrm{f}}}$, where $L$ is the window length and $n_{\mathrm{f}}$ is the number of features at each time step.

The feature tokeniser applies a shared linear projection to the complete input feature vector at each time step, producing one token per time step with a common embedding dimension:

$$T = xW_{\mathrm{proj}} + b_{\mathrm{proj}} \tag{1}$$

Here, $W_{\mathrm{proj}}$ and $b_{\mathrm{proj}}$ are trainable projection parameters, $T \square \mathrm{R}^{L \times d}$ is the projected token matrix, and $d$ is the embedding dimension.

A trainable CLS vector is added to the front of the token sequence to obtain a learned, window-level representation through self-attention. Each component of this vector is initialized from a uniform distribution:

$$e_{\text{CLS},j} \sim \text{U}\left(-\frac{1}{\sqrt{d}}, \frac{1}{\sqrt{d}}\right), \qquad j=1,\ldots,d \tag{2}$$

Here, $e_{\text{CLS},j}$ is the $j$-th component of the CLS vector, and $\text{U}$ denotes the uniform distribution. The CLS vector is shared by all samples. Its parameters are optimized together with the other model parameters through backpropagation.

After the CLS token is added, the input becomes:

$$T^{(0)}=[e_{\text{CLS}};T] \tag{3}$$

The semicolon denotes concatenation along the token dimension, and $T^{(0)} □ \text{R}^{(L+1)\times d}$.

The Transformer module uses multi-head self-attention to capture relationships among the tokens. Each attention head uses scaled dot-product attention:

$$\text{Attention}(Q,K,V)=\text{softmax}\left(\frac{QK^{□}}{\sqrt{d_k}}\right)V \tag{4}$$

Here, $Q$, $K$, and $V$ are the query, key, and value matrices, respectively. They are obtained from the input representation through linear mappings. The quantity $d_k$ is the key dimension of one attention head, and □ denotes matrix transposition.

The outputs of all attention heads are concatenated and then linearly projected to obtain the multi-head self-attention (MHSA) output:

$$\text{MHSA}=\text{Concat}(\text{Attention}_1,\ldots,\text{Attention}_H)W_O+b_O \tag{5}$$

Here, $H$ is the number of attention heads, and $W_O$ and $b_O$ are the output projection parameters.

Layer normalization is applied along the embedding dimension of each token:

$$\text{LayerNorm}(\text{h})=\gamma \odot \frac{\text{h}-\mu(\text{h})}{\sqrt{\sigma^2(\text{h})+\epsilon}}+\beta \tag{6}$$

Here, $\text{h}$ is a token representation, and $\mu(\text{h})$ and $\sigma^2(\text{h})$ are its mean and variance across the embedding dimension. The parameters $\gamma$ and $\beta$ are trainable scaling and shifting parameters, respectively. The quantity $\epsilon$ is a small positive constant for numerical stability, and □ denotes element-wise multiplication.

The Transformer module uses pre-attention normalization. Its update process is:

$$U^{(l)}=T^{(l-1)}+\mathrm{MHSA}_l\left(\mathrm{LayerNorm}\left(T^{(l-1)}\right)\right) \tag{7}$$

$$T^{(l)}=U^{(l)}+\mathrm{FFN}_l\left(\mathrm{LayerNorm}\left(U^{(l)}\right)\right) \tag{8}$$

Here, $l$ is the module index, and $T^{(l-1)}$ is the input to that module. The quantity $U^{(l)}$ denotes the intermediate representation after the attention residual connection. Following layer normalization, the tensor passes through a feed-forward network whose final linear projection restores the representation to the model dimension. The resulting output is then added to $U^{(l)}$ through a residual connection to obtain the module output $T^{(l)}$.

The feed-forward network (FFN) uses a Rectified Gated Linear Unit (ReGLU) activation [34]:

$$\mathrm{ReGLU}(A,B)=A\odot\mathrm{ReLU}(B)=A\odot\max(B,0) \tag{9}$$

Here, $A$ and $B$ are two submatrices obtained by splitting the first linear layer output into two equal parts along the feature dimension. The term $\mathrm{ReLU}(B)$ acts as a gate, which is applied to $A$ through element-wise multiplication.

After the input passes through $N_{\mathrm{T}}$ Transformer modules, the CLS representation is extracted from the final token matrix:

$$\mathrm{h}_{\mathrm{CLS}}=T^{(N_{\mathrm{T}})}[0,:] \tag{10}$$

Here, $N_{\mathrm{T}}$ is the total number of Transformer modules, and $T^{(N_{\mathrm{T}})}[0,:]$ denotes the first row of the final token matrix under zero-based indexing. This representation then passes through layer normalization and a ReLU activation to produce the FTTE feature:

$$x_{\mathrm{FTTE}}=\mathrm{ReLU}\left(\mathrm{LayerNorm}\left(\mathrm{h}_{\mathrm{CLS}}\right)\right) \tag{11}$$

Here, $x_{\mathrm{FTTE}} □ \mathrm{R}^d$ is the aggregated feature representation of the current input window.

The flattened input window is concatenated with the learned FTTE representation and

passed to LGBM:

$$x_{\text{LGBM}}=\text{Concat}(\text{Flatten}(x),x_{\text{FTTE}}) \tag{12}$$

The term $\text{Flatten}(x)$ contains both the original and enhanced features from the input window.

#### 3.3.2.2 LGBM

Light Gradient Boosting Machine (LGBM) constructs a nonlinear mapping from the fused features to the prediction target through an ensemble of gradient-boosted regression trees. For electricity price or demand prediction, the model is expressed as:

$$\hat{\tilde{y}}_{\text{LGBM}}=F_M(x_{\text{LGBM}})=F_0+\eta\sum_{m=1}^{M} f_m(x_{\text{LGBM}}) \tag{13}$$

Here, $\hat{\tilde{y}}_{\text{LGBM}}$ is the prediction on the normalized scale, $F_M$ is the final ensemble prediction function, $F_0$ is the initial prediction, $\eta$ is the learning rate, $M$ is the number of regression trees, and $f_m$ is the regression tree added at iteration $m$. Electricity price and demand each use a separate LGBM model.

The model uses squared error as its optimization objective:

$$\text{L}_{\text{LGBM}}=\frac{1}{2N}\sum_{i=1}^{N}\left[\tilde{y}_i-F_M(x_{\text{LGBM},i})\right]^2 \tag{14}$$

Here, $N$ is the number of training samples, $i$ is the sample index, $\tilde{y}_i$ is the normalized actual target value, and $x_{\text{LGBM},i}$ is the fused feature vector of sample $i$.

At iteration $m$, the negative gradient of the single-sample loss is calculated from the current prediction:

$$r_i^{(m)}=-\frac{\partial\left[\frac{1}{2}(\tilde{y}_i-\xi)^2\right]}{\partial\xi}\Big|_{\xi=F_{m-1}(x_{\text{LGBM},i})}=\tilde{y}_i-F_{m-1}(x_{\text{LGBM},i}) \tag{15}$$

Here, $\xi$ is a temporary scalar prediction argument for differentiation, and $r_i^{(m)}$ is the normalized prediction error that remains unexplained by the current ensemble.

For the squared-error objective, the new regression tree is fitted to the current residuals by approximately solving the following least-squares problem [35]:

$$f_m=\underset{f \square \mathrm{F}}{\mathrm{argmin}} \sum_{i=1}^{N} \left[r_i^{(m)}-f\left(x_{\mathrm{LGBM},i}\right)\right]^2 \tag{16}$$

Here, $\mathrm{F}$ is the set of regression tree functions that satisfy the model structural constraints.

The ensemble is then updated according to the learning rate:

$$F_m\left(x_{\mathrm{LGBM}}\right)=F_{m-1}\left(x_{\mathrm{LGBM}}\right)+\eta f_m\left(x_{\mathrm{LGBM}}\right) \tag{17}$$

After $M$ iterations, the prediction is restored to its original scale through inverse normalization:

$$\hat{y}_{\mathrm{LGBM}}=y_{\min}+\left(y_{\max}-y_{\min}\right)\hat{\tilde{y}}_{\mathrm{LGBM}} \tag{18}$$

Here, $y_{\min}$ and $y_{\max}$ are the minimum and maximum training target values, respectively, and $\hat{y}_{\mathrm{LGBM}}$ is the prediction on the original target scale.

### 3.3.3 Optimization

The optimization aims to improve the model’s ability to capture electricity price fluctuations. Different weights are assigned to the maximum and minimum price values identified within each window of 12 data points to evaluate their effects on prediction performance. Pearson and Spearman correlation analyses are then used to examine the relationships between electricity price and demand and to support the selection of demand-related inputs for residual learning. Finally, residual learning models and corrects the remaining prediction errors.

#### 3.3.3.1 Correlation analysis

Correlation analysis uses Pearson and Spearman coefficients to quantify linear and monotonic relationships, respectively. We report nominal p-values as descriptive indicators, subject to the independence assumptions of the tests.

The Pearson correlation coefficient measures the strength and direction of the linear relationship between two variables:

$$\rho_P=\frac{\sum_{i=1}^{N_c}(v_i-\bar{v})(z_i-\bar{z})}{\sqrt{\sum_{i=1}^{N_c}(v_i-\bar{v})^2\sum_{i=1}^{N_c}(z_i-\bar{z})^2}} \tag{19}$$

Here, $N_c$ is the number of valid paired observations, and $v_i$ and $z_i$ are the paired observations of the two variables under analysis. The quantities $\overline{v}$ and $\overline{z}$ are their respective sample means. The coefficient $\rho_P$ ranges from $-1$ to $1$, provided that both variables have nonzero variance. Its sign indicates the direction of the linear relationship, and its absolute value indicates the strength.

The Pearson correlation p-value assesses the observed association under the null hypothesis that the population Pearson correlation coefficient is zero. For independent observations from a bivariate normal distribution, the two-sided p-value is calculated as:

$$t_P = \rho_P \sqrt{\frac{N_c-2}{1-\rho_P^2}}, \qquad p_P = 2\left[1-\mathrm{C}_{t,N_c-2}\left(|t_P|\right)\right] \tag{20}$$

Here, $t_P$ is the Pearson test statistic, $p_P$ is its two-sided p-value, and $\mathrm{C}_{t,N_c-2}$ is the cumulative distribution function of Student’s $t$-distribution with $N_c-2$ degrees of freedom.

The Spearman rank correlation coefficient measures the strength and direction of the monotonic relationship between two variables. It is calculated as the Pearson correlation coefficient of their ranks:

$$\rho_S = \frac{\sum_{i=1}^{N_c}\left(v_i^{\mathrm{rank}}-\overline{v}^{\mathrm{rank}}\right)\left(z_i^{\mathrm{rank}}-\overline{z}^{\mathrm{rank}}\right)}{\sqrt{\sum_{i=1}^{N_c}\left(v_i^{\mathrm{rank}}-\overline{v}^{\mathrm{rank}}\right)^2 \sum_{i=1}^{N_c}\left(z_i^{\mathrm{rank}}-\overline{z}^{\mathrm{rank}}\right)^2}} \tag{21}$$

Here, $v_i^{\mathrm{rank}}$ and $z_i^{\mathrm{rank}}$ are the ranks of $v_i$ and $z_i$, respectively. The quantities $\overline{v}^{\mathrm{rank}}$ and $\overline{z}^{\mathrm{rank}}$ are their mean ranks. Tied observations receive their average rank. The coefficient $\rho_S$ ranges from $-1$ to $1$, provided that neither rank sequence is constant. Its sign indicates the direction of the monotonic relationship, and its absolute value indicates the strength.

The Spearman correlation p-value assesses the observed association under the null hypothesis that the population Spearman correlation coefficient is zero. For a sufficiently large sample of independent observations, the two-sided p-value is approximated as:

$$t_S = \rho_S \sqrt{\frac{N_c-2}{1-\rho_S^2}}, \qquad p_S \approx 2\left[1-\mathrm{C}_{t,N_c-2}\left(|t_S|\right)\right] \tag{22}$$

Here, $t_S$ is the Spearman test statistic, and $p_S$ is its approximate two-sided p-value. For both tests, a p-value below 0.05 indicates a statistically significant association at the 0.05 significance level under the stated assumptions. Temporal dependence in electricity price and demand data should be considered when these p-values are interpreted.

The correlation results support the selection of demand-related features for residual learning. The selected features form the residual-model input vector $u_t$. Each component of $u_t$ must be available at the forecast origin.

#### 3.3.3.2 Residual learning

Residual Learning (RL) estimates the error between the observed price and the baseline LGBM prediction. The residual is defined on the original price scale as:

$$r_t = y_t - \hat{y}_t \tag{23}$$

Here, $t$ is the time index, $y_t$ is the actual electricity price, and $\hat{y}_t$ is the baseline LGBM price prediction. The quantity $r_t$ is the residual after baseline prediction, which differs from the internal boosting residual in Eq. (15).

Four types of residual correction are considered: constant residual correction, proportional residual correction, linear residual correction, and machine-learning residual correction. Their predicted residuals are expressed as:

$$\hat{r}_t = \begin{cases} c_{\text{const},\hat{s}_t}, & \text{constant residual correction,} \\ k_{\text{prop},\hat{s}_t}\hat{y}_t, & \text{proportional residual correction,} \\ k_{\text{lin},\hat{s}_t}\hat{y}_t + c_{\text{lin},\hat{s}_t}, & \text{linear residual correction,} \\ R_\theta(u_t), & \text{machine-learning residual correction.} \end{cases} \tag{24}$$

Here, $\hat{r}_t$ is the predicted residual, and $\hat{s}_t \square \{0,1\}$ is the predicted price state. For each state $s$, $c_{\text{const},s}$ is the constant residual correction, $k_{\text{lin},s}$ and $c_{\text{lin},s}$ are the slope and intercept of the linear residual model, and $k_{\text{prop},s}$ is the proportional residual correction coefficient. The function $R_\theta$ is a machine-learning residual model with parameter set $\theta$.

The constant, linear, and proportional correction parameters are estimated separately for the two states from training data. MAE is used to determine the constant correction parameters, MPE is used to determine the linear correction parameters, and the proportional correction parameters are estimated using the least-squares method. During prediction, the estimated state determines which parameter set is applied.

Price states are labelled using interquartile range (IQR)-based thresholds, and a Transformer predicts the state used to select correction. State 1 represents electricity prices outside the thresholds, and state 0 represents prices within the thresholds.

The IQR and the lower and upper price thresholds are calculated as:

$$\mathrm{IQR}=q_3-q_1, \tag{25}$$

$$q_{\mathrm{low}}=q_1-\kappa\,\mathrm{IQR}, \tag{26}$$

$$q_{\mathrm{up}}=q_3+\kappa\,\mathrm{IQR}. \tag{27}$$

Here, $q_1$ and $q_3$ are the first and third quartiles of the training electricity prices, respectively. The quantities $q_{\mathrm{low}}$ and $q_{\mathrm{up}}$ are the lower and upper thresholds, and $\kappa$ is a non-negative threshold coefficient. The thresholds are determined from the final 20% of the test set and kept fixed for subsequent state classification.

Electricity prices are converted into a binary sequence according to their positions relative to these thresholds:

$$s_t=\begin{cases}1, & y_t<q_{\mathrm{low}} \text{ or } y_t>q_{\mathrm{up}},\\ 0, & q_{\mathrm{low}}\le y_t\le q_{\mathrm{up}}.\end{cases} \tag{28}$$

Here, $s_t$ is the observed price state. These observed states provide the labels for state-model training and the basis for estimation of the state-specific correction parameters.

The Transformer uses a historical binary sequence to estimate the probability that tthe price at the next time step lies outside the IQR-based bounds:

$$p_t=f_{\mathrm{Transformer}}(s_{t-w},\ldots,s_{t-1}) \tag{29}$$

Here, $f_{\mathrm{Transformer}}$ is the state prediction model, $w$ is the historical window length, and $p_t \square [0,1]$ is the predicted probability of state 1.

The predicted state is obtained through a probability threshold:

$$\hat{s}_t=\begin{cases}1, & p_t\ge\tau,\\ 0, & p_t<\tau.\end{cases} \tag{30}$$

Here, $\tau \square (0,1)$ is the classification threshold. The predicted state $\hat{s}_t$ selects the corresponding constant, linear, or proportional correction parameters in Eq. (24), without requiring the actual electricity price at time $t$.

The machine-learning residual correction methods include Categorical Boosting (CatBoost), Random Forest (RF), LGBM, and Extreme Gradient Boosting (XGBoost). These models are used as alternative implementations of $R_\theta$ in Eq. (24). Each model takes the selected feature vector $u_i$ as input and the baseline residual $r_i$ as its training target. These models predict residuals, which are added to the baseline price forecast.

CatBoost combines successive regression trees to improve the residual estimate. Its additive update is expressed as:

$$\hat{r}_i^{(m)}=\hat{r}_i^{(m-1)}+\eta_{\mathrm{CB}} f_m^{\mathrm{CB}}(u_i) \tag{31}$$

Here, $\hat{r}_i^{(m)}$ is the predicted residual for training sample $i$ after iteration $m$, $\eta_{\mathrm{CB}}$ is the CatBoost learning rate, and $f_m^{\mathrm{CB}}$ is the regression tree added at that iteration.

Random Forest combines regression trees trained on bootstrap samples. A random subset of features is considered at each split. The predicted residual is the average of the individual tree outputs:

$$\hat{r}_i=\frac{1}{M_{\mathrm{RF}}}\sum_{j=1}^{M_{\mathrm{RF}}} f_j^{\mathrm{RF}}(u_i) \tag{32}$$

Here, $M_{\mathrm{RF}}$ is the number of random forest trees, $j$ is the tree index, and $f_j^{\mathrm{RF}}$ is the prediction function of tree $j$.

XGBoost estimates residuals through an additive tree model with a regularized objective. At iteration $m$, the objective for the new tree is expressed as follows, with terms constant in that tree omitted:

$$\mathrm{L}_{\mathrm{XGB}}^{(m)}=\sum_{i=1}^{N_r}\mathrm{loss}\left(r_i,\hat{r}_i^{(m-1)}+f_m^{\mathrm{XGB}}(u_i)\right)+\alpha_{\mathrm{XGB}}J_m+\frac{\lambda_{\mathrm{XGB}}}{2}\sum_{j=1}^{J_m}\omega_{m,j}^2 \tag{33}$$

Here, $N_r$ is the number of residual-training samples, and $\mathrm{loss}$ is the prediction loss function. The function $f_m^{\mathrm{XGB}}$ is the new regression tree, $J_m$ is its number of leaves, and $\omega_{m,j}$ is the output value of leaf $j$. The parameters $\alpha_{\mathrm{XGB}}$ and $\lambda_{\mathrm{XGB}}$ control the penalties on the number of leaves and the magnitude of leaf outputs, respectively.

For each correction method, the final electricity price prediction is obtained by adding the predicted residual to the baseline prediction:

$$\hat{y}_{\text{final},t}=\hat{y}_t+\hat{r}_t \tag{34}$$

Here, $\hat{y}_{\text{final},t}$ is the corrected electricity price prediction. The predicted residual $\hat{r}_t$ must be expressed on the original price scale before addition.

## 3.4 Evaluation

Error evaluation quantifies the differences between predicted and observed values. It is essential for assessing predictive accuracy, identifying systematic bias, and comparing forecasting methods. MAE and MPE are used for the stated calibration tasks, MSE, RMSE, MAE and $R^2$ are used to evaluate forecasts. Mean Absolute Error (MAE) is used for linear calibration, and Mean Percentage Error (MPE) is used for proportional calibration. Mean Squared Error (MSE), Root Mean Squared Error (RMSE), MAE, and the Coefficient of Determination ($R^2$) are used to evaluate model performance.

### 3.4.1 MSE

MSE measures the average squared deviation between predicted and actual values:

$$\text{MSE}=\frac{1}{N_e}\sum_{i=1}^{N_e}\left(y_i-\hat{y}_i\right)^2 \tag{35}$$

Here, $N_e$ is the number of evaluation samples, $y_i$ is the actual target value, and $\hat{y}_i$ is the prediction of the model under evaluation. For the baseline model, $\hat{y}_i=\hat{y}_{\text{LGBM},i}$; for a residual-corrected model, $\hat{y}_i=\hat{y}_{\text{final},i}$.

### 3.4.2 RMSE

RMSE is the square root of MSE and expresses prediction error in the original target units:

$$\text{RMSE}=\sqrt{\frac{1}{N_e}\sum_{i=1}^{N_e}\left(y_i-\hat{y}_i\right)^2} \tag{36}$$

### 3.4.3 MAE

MAE measures the average absolute deviation between predicted and actual values:

$$\text{MAE}=\frac{1}{N_e}\sum_{i=1}^{N_e}\left|y_i-\hat{y}_i\right| \tag{37}$$

### 3.4.4 MPE

MPE measures the average signed percentage difference between actual and predicted values:

$$\text{MPE}=\frac{100\%}{N_e}\sum_{i=1}^{N_e}\frac{y_i-\hat{y}_i}{y_i} \tag{38}$$

This expression requires nonzero actual values for all included samples.

### 3.4.5 $R^2$

The coefficient of determination compares the sum of squared prediction errors with the total sum of squared deviations of the actual values:

$$R^2=1-\frac{\sum_{i=1}^{N_e}(y_i-\hat{y}_i)^2}{\sum_{i=1}^{N_e}(y_i-\bar{y})^2} \tag{39}$$

Here, $\bar{y}=\frac{1}{N_e}\sum_{i=1}^{N_e}y_i$ is the mean actual target value in the evaluated split. This expression requires nonzero variation in the actual values.

# 4 Results

Section 4.1 evaluates feature configurations, Section 4.2 examines weighting, demand-related inputs, and residual correction.

## 4.1 Feature layer

This section presents the feature layer analysis across three cases. Case 3 examines different combinations of original, enhanced, and extracted features to identify an effective input configuration for the FTTE-LGBM model. Cases 1 and 2 further evaluate the selected configuration using regular and irregular electricity price data, respectively, to assess its forecasting performance under different price dynamics.

### 4.1.1 Case 3

This comparison evaluates how feature-layer input combinations affect electricity price and demand forecasting performance and identifies the most effective configuration. Cases 3-1 to 3-8 differ in the combinations of original, enhanced, and extracted features supplied to the FTTE-LGBM model. Across all eight cases, FTTE-extracted features are consistently included in the LGBM inputs. Detailed feature definitions and input configurations are provided in the Methods section. The results of price and demand from Case 3-1 to Case 3-8 are shown in Figure 6(a) and Figure 6(b), respectively. The error metric for Case 3 are shown in Table 7.

Table 7. Error metric for Case 3

| Case | Target | MSE | RMSE | MAE | $R^2$ |
| ---: | ---: | ---: | ---: | ---: | ---: |
| 3-1 | price | 14814.2226 | 121.7137 | 80.3440 | -0.0694 |
| 3-2 | price | 8407.8847 | 91.6945 | 63.0939 | 0.3930 |
| 3-3 | price | 14885.0534 | 122.0043 | 86.3478 | -0.0745 |
| 3-4 | price | 4275.8719 | 65.3902 | 38.1299 | 0.6913 |
| 3-5 | price | 13146.6519 | 114.6588 | 80.4085 | 0.0510 |
| 3-6 | price | 2535.3387 | 50.3521 | 24.8951 | 0.8170 |
| 3-7 | price | 13167.2377 | 114.7486 | 87.2112 | 0.0495 |
| 3-8 | price | 2442.3209 | 49.4198 | 24.3564 | 0.8237 |
| 3-1 | demand | 268453.3102 | 518.1248 | 412.2877 | -0.2954 |
| 3-2 | demand | 55215.8263 | 234.9805 | 165.5323 | 0.7336 |
| 3-3 | demand | 248400.2474 | 498.3977 | 381.4896 | -0.1987 |
| 3-4 | demand | 11472.6466 | 107.1104 | 70.0191 | 0.9446 |
| 3-5 | demand | 234544.4642 | 484.2979 | 380.7909 | -0.1318 |
| 3-6 | demand | 6141.8116 | 78.3697 | 38.5909 | 0.9704 |
| 3-7 | demand | 227548.5778 | 477.0205 | 389.8279 | -0.0980 |
| 3-8 | demand | 5466.0387 | 73.9327 | 38.7769 | 0.9736 |

Figure 6(a) and (b) compare the predicted and actual electricity prices and demand, respectively, across the eight feature-layer input configurations. Together with the configurations in Table 5 and the metrics in Table 7, the results are discussed as follows.

a) Strong tracking. For electricity price prediction, Cases 3-6 and 3-8 show the closest agreement with actual prices, capturing most spikes and deep troughs with nearly identical predictions. For electricity demand prediction, Cases 3-4, 3-6, and 3-8 demonstrate strong tracking performance. Case 3-8 closely reproduces the periodic peaks and troughs throughout the sequence, with only minor deviations near the final deep trough, and its predictions nearly overlap with those of Case 3-6. Case 3-4 also tracks demand closely, including the sharp decline near the end. For Cases 3-6 and 3-8, the combination of original and extracted features provides access to both the input information and learned feature representations, which may explain their effective tracking of price fluctuations and demand patterns.

b) Partial tracking. Cases 3-2 and 3-4 partially follow price fluctuations but underestimate extreme movements. For demand prediction, Case 3-2 develops an upward drift in the later stages, indicating deteriorating agreement with actual demand toward the end of the sequence. The stronger visual agreement of Cases 3-6 and 3-8 compared with Case 3-2 suggests that original features provide a more effective basis for feature fusion than weather data within the configurations examined in this experiment.

c) Poor tracking and shared limitations. Cases 3-1, 3-3, and 3-7 produce smoother predictions that miss several sharp price movements with limited responses to abrupt changes, while Case 3-5 deviates substantially from the observed price pattern. For demand prediction, Cases 3-1, 3-3, 3-5, and 3-7 similarly produce overly smooth predictions that underestimate fluctuations. These smooth responses suggest that the corresponding feature combinations are less effective at representing local variations. Despite their different tracking performance, all eight cases fail to capture the initial price spike exceeding 600, highlighting a shared limitation in predicting rare extreme prices.

d) Quantitative comparison and interpretation. Table 7 quantifies the differences observed in Figure 6. Case 3-8 achieves the lowest MSE/RMSE and highest $R^2$ among the tested configurations. For electricity price prediction, it yields the lowest MSE, RMSE, and MAE of 2442.3209, 49.4198, and 24.3564, respectively, and the highest $R^2$ of 0.8237. For demand prediction, it also achieves the lowest MSE and RMSE of 5466.0387 and 73.9327, respectively, and the highest $R^2$ of 0.9736. Compared with Case 3-6, Case 3-8 reduces RMSE by 1.85% for price and 5.66% for demand, although its demand MAE is slightly higher (38.7769 versus 38.5909).

One possible explanation is that the enhanced features add lagged and rolling-statistic information that LGBM can exploit. Furthermore, because RMSE gives greater weight to larger deviations, the lower demand RMSE alongside the slightly higher MAE is consistent with a reduced contribution from larger errors, accompanied by a small increase in average absolute error. Although the nearly overlapping predictions indicate limited additional visual benefit from the enhanced features, the metrics reveal measurable improvements. Case 3-6 therefore offers a more parsimonious configuration with similarly strong visual tracking, while Case 3-8 provides the best overall numerical accuracy.

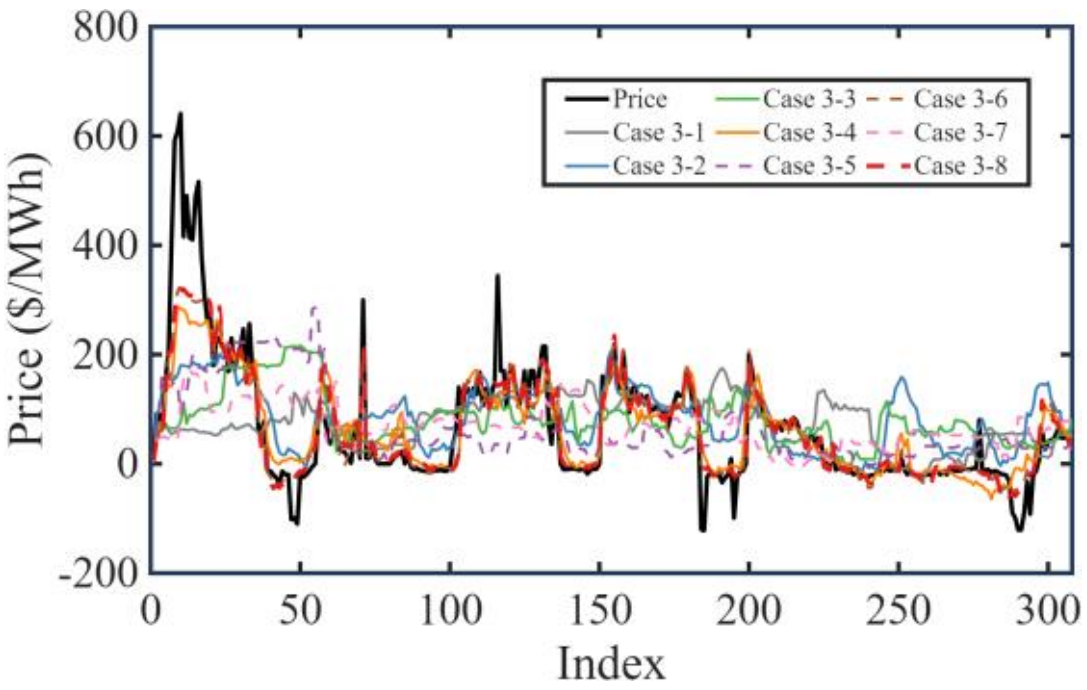

(a) Price

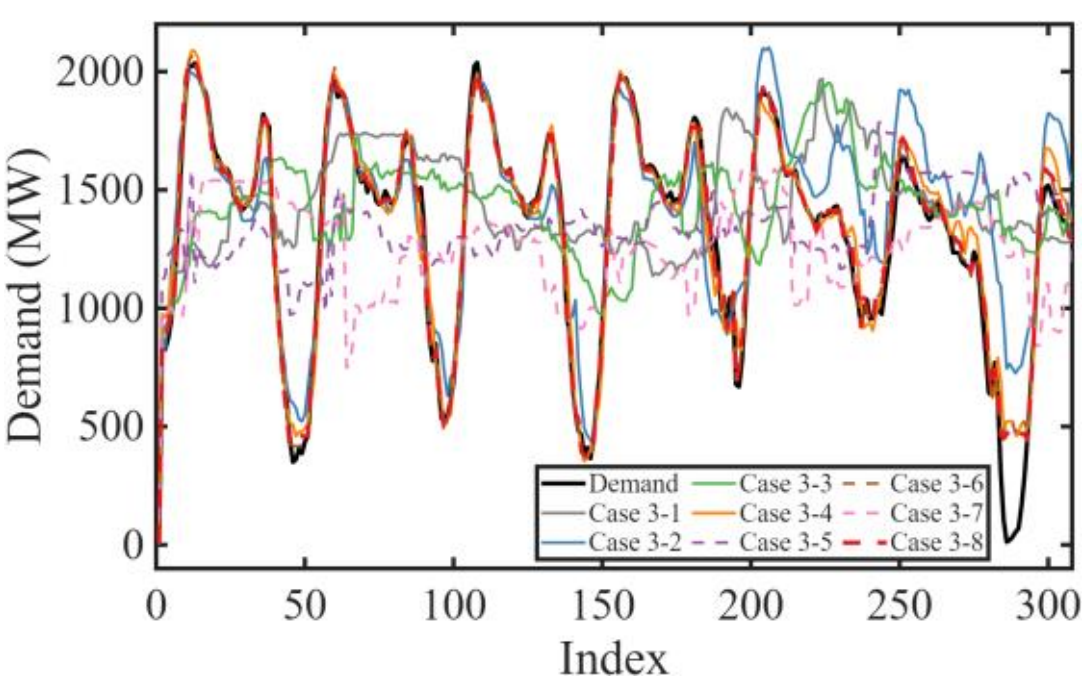

(b) Demand

Figure 6.The results of price and demand from Case 3-1 to Case 3-8

### 4.1.2 Case 1 vs Case 2

Based on the test results in Section 4.1.1, both Case 1 and Case 2 used the original feature and enhanced feature as input setting to FTTE (Parameters of Case 1 and Case 2 are shown in Table 8), and the original feature, enhanced feature, and extracted feature as input setting to LGBM. The error metric for Case 1 and Case 2 are shown in Table 9. The price prediction results are shown in Figure 7, and the demand prediction results are shown in Figure 8.

Table 8. Parameters of Case 1 and Case 2

| Case | The input of FTTE | The input of LGBM | data | Ratio |
| --- | --- | --- | --- | --- |
| 1-3 | original feature, enhance feature | original feature, enhance feature, extracted feature | 1 | Training: Test=8:2 |
| 1-4 | | | | Training: Validation: Test=8:1:1 |
| 2-3 | original feature, enhance feature | original feature, enhance feature, extracted feature | 2 | Training: Test=8:2 |
| 2-4 | | | | Training: Validation: Test=8:1:1 |

Table 9. Error metric for Case 1 and Case 2

| Case | Target | Set | MSE | RMSE | MAE | $R^2$ |
| --- | --- | --- | --- | --- | --- | --- |
| 1-1 | price | Test | 2650.8544 | 51.4864 | 35.2987 | 0.4257 |
| 1-2 | price | Validation | 2135.9665 | 46.2165 | 28.7788 | 0.4819 |
| 1-2 | price | Test | 3127.0974 | 55.9205 | 45.7490 | -0.0393 |
| 1-3 | price | Test | 1100.6299 | 33.1757 | 28.2737 | 0.7616 |
| 1-4 | price | Validation | 1032.3042 | 32.1295 | 23.9144 | 0.7496 |
| 1-4 | price | Test | 400.6348 | 20.0159 | 16.9418 | 0.8668 |
| 2-1 | price | Test | 99290.1009 | 315.1033 | 262.5461 | -23.9033 |
| 2-2 | price | Validation | 46865.6358 | 216.4847 | 122.3212 | -10.8404 |
| 2-2 | price | Test | 320519.8417 | 566.1447 | 529.8450 | -80.7304 |
| 2-3 | price | Test | 694310.6562 | 833.2531 | 658.9110 | -173.1424 |
| 2-4 | price | Validation | 5514.3417 | 74.2586 | 50.3306 | -0.3932 |
| 2-4 | price | Test | 30884.8216 | 175.7408 | 136.7702 | -6.8754 |
| 1-1 | demand | Test | 42377.2047 | 205.8572 | 177.1684 | 0.6975 |
| 1-2 | demand | Validation | 26710.9666 | 163.4349 | 150.2460 | 0.8541 |
| 1-2 | demand | Test | 37411.6863 | 193.4210 | 146.4394 | 0.5360 |
| 1-3 | demand | Test | 22755.4516 | 150.8491 | 127.1850 | 0.8376 |
| 1-4 | demand | Validation | 6557.9941 | 80.9814 | 66.0370 | 0.9642 |
| 1-4 | demand | Test | 7384.9732 | 85.9359 | 67.4151 | 0.9084 |
| 2-1 | demand | Test | 130419.1180 | 361.1359 | 294.2282 | -0.1905 |
| 2-2 | demand | Validation | 158236.5268 | 397.7896 | 249.2464 | -0.3702 |
| 2-2 | demand | Test | 1064431.2385 | 1031.7128 | 1009.8565 | -9.2740 |
| 2-3 | demand | Test | 29347.8648 | 171.3122 | 127.0433 | 0.7321 |
| 2-4 | demand | Validation | 12449.7904 | 111.5786 | 82.1066 | 0.8922 |
| 2-4 | demand | Test | 7789.2965 | 88.2570 | 72.3287 | 0.9248 |

Figure 7 shows the electricity price prediction results after adjusting the feature input configuration. Compared with Figure 3, Case 1-3 and Case 1-4 follow the overall trend of regular electricity prices well, and reproduce the transitions between positive and negative prices. Case 1-4 is particularly close to the actual curve at the main peaks and during the decline phase. For irregular electricity prices, Case 2-4 reflects more local fluctuations and partial peak-trough transitions compared with the persistent underestimation seen in Case 2-2, which indicates that the revised input feature combination better captures parts of the fluctuation pattern. However, noticeable local overestimation remains during the testing phase, and Case 2-3 also shows a continued deviation from actual values. Overall, the improvement in prediction is mainly reflected in the trend-tracking ability under certain conditions, while the fluctuation amplitude of irregular electricity prices is still not sufficiently captured.

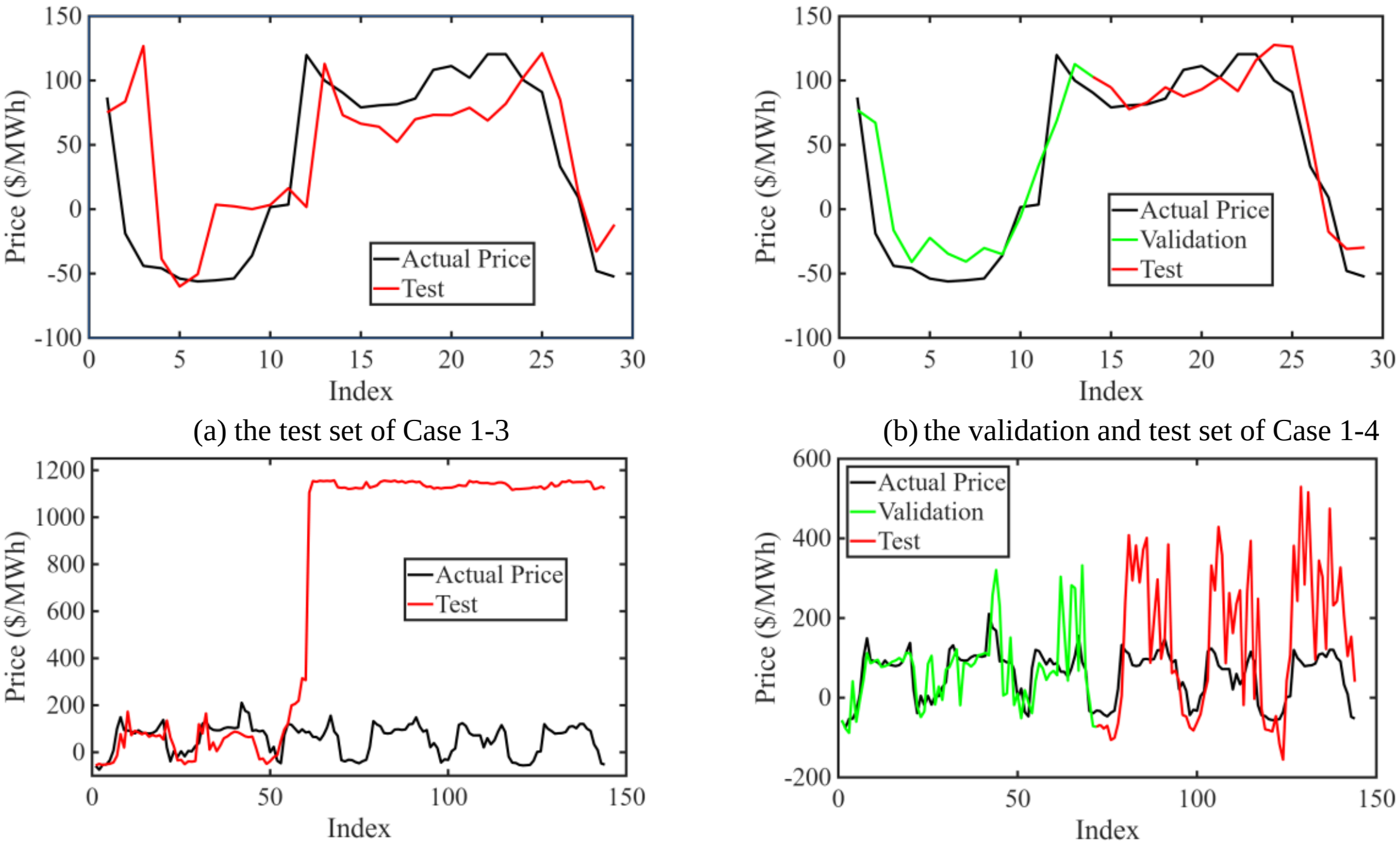

(a) the test set of Case 1-3

(b) the validation and test set of Case 1-4

(c) the test set of Case 2-3

(d) the validation and test set of Case 2-4

Figure 7. The result of price in Case 1 and Case 2

Figure 8 shows the electricity demand predictions obtained after adjusting the feature input configurations. Compared with the results in Figure 4, Cases 1-3 and 1-4 reproduce the main rising and falling demand trends relatively well, with Case 1-4 showing improved tracking of the peaks and the final decline. Over longer periods, Cases 2-3 and 2-4 capture the recurring peak–trough structure, with the test predictions of Case 2-4 more closely matching actual demand. The issues of overall overestimation and insufficient decline at troughs observed for Case 2-2 in **Error! Unknown switch argument.** are also alleviated. Although deviations remain at local peaks and troughs, the demand prediction shows more noticeable improvement in overall trend, periodic structure, and trough tracking, which suggests that the corrected feature combination is more effective for data that have relatively stable regularity.

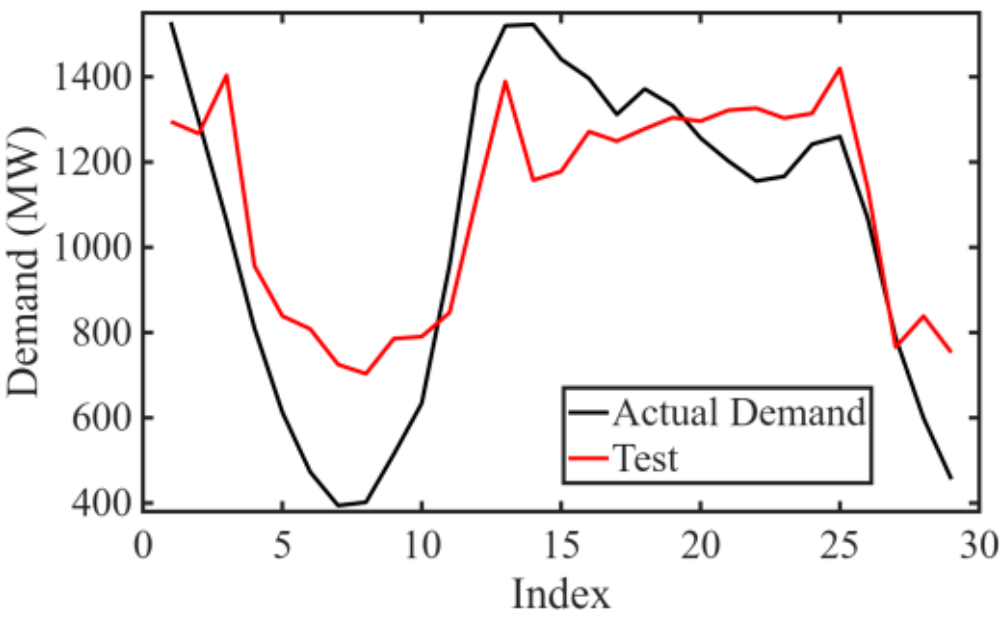

(a) the test set of Case 1-3

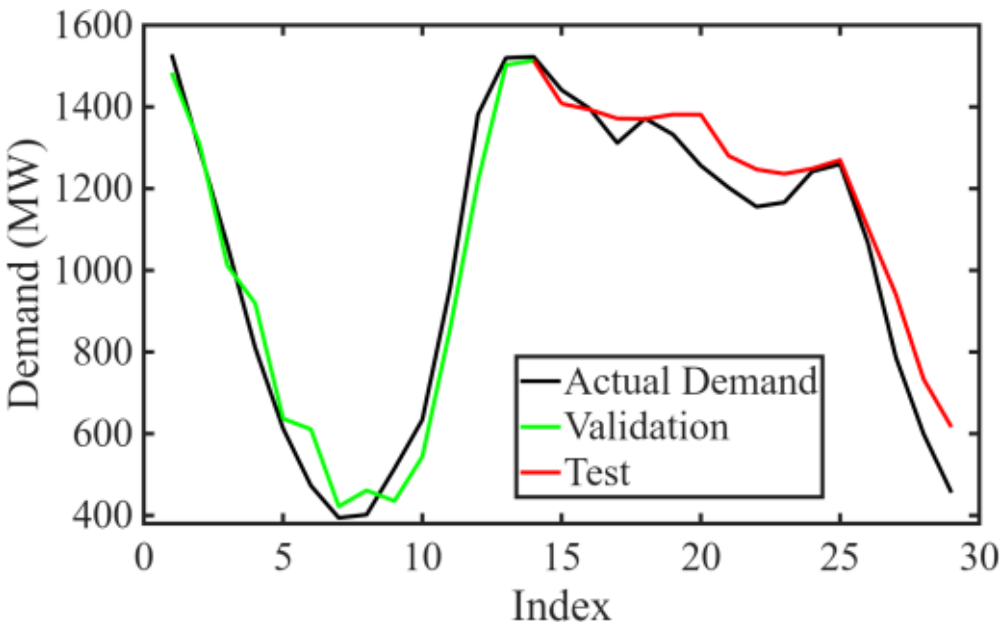

(b) the validation and test set of Case 1-4

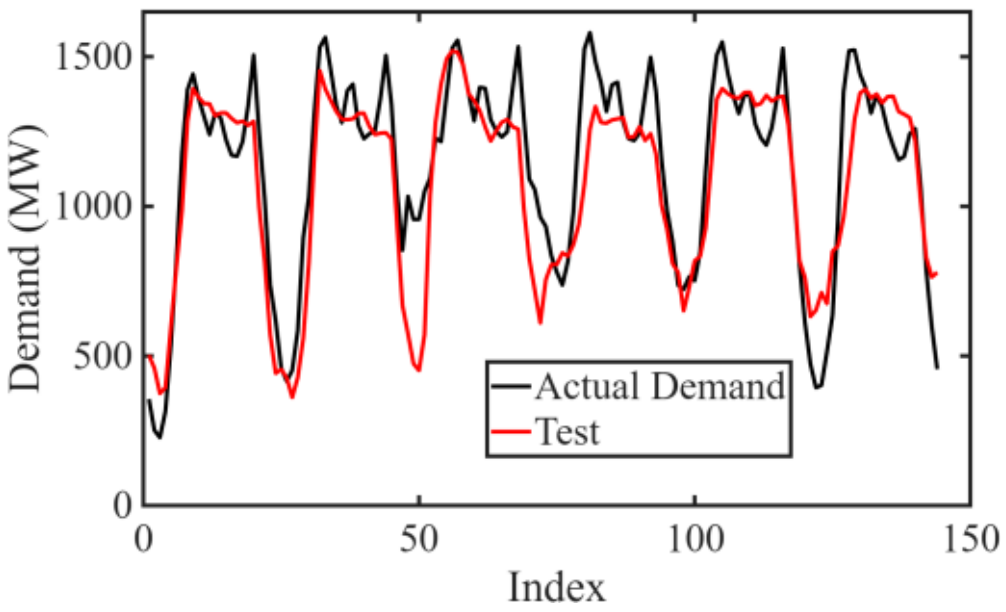

(c) the test set of Case 2-3

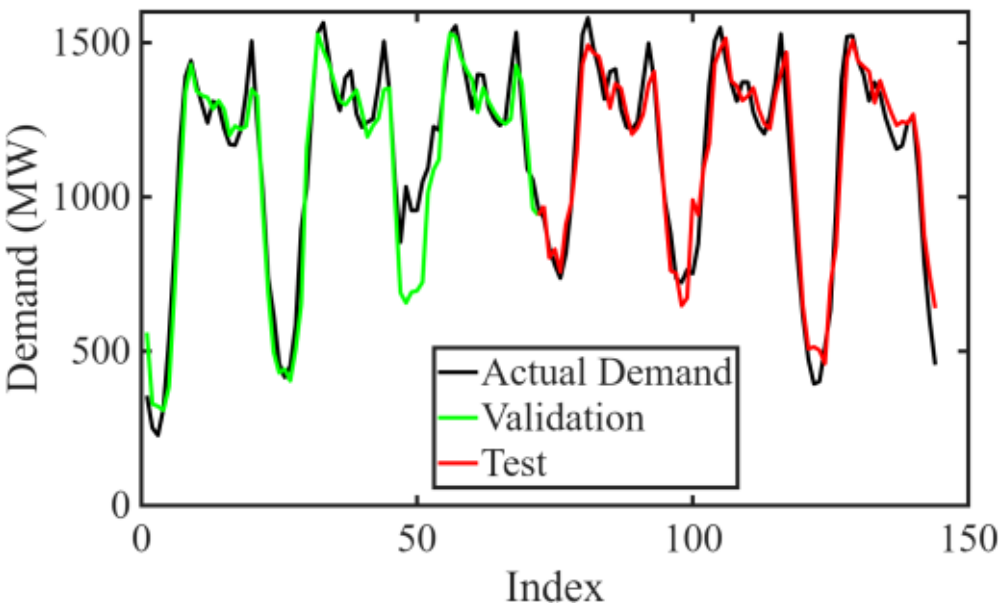

(d) the validation and test set of Case 2-4

Figure 8. The result of demand in Case 1 and Case 2

Table A.9 compares the prediction errors before and after the feature input changes. For regular electricity prices, Cases 1-3 and 1-4 reduce test RMSE by 35.56% and 64.21% compared with Cases 1-1 and 1-2, respectively. Their $R^2$ values increase to 0.7616 and 0.8668. For irregular electricity prices, Case 2-4 reduces test RMSE by 68.96% compared with Case 2-2. However, its $R^2$ remains negative at −6.8754. Case 2-3 produces larger price prediction errors than Case 2-1. For demand prediction, all four cases show improvements. Cases 1-3, 1-4, 2-3, and 2-4 reduce test RMSE by 26.72%, 55.57%, 52.56%, and 91.45% compared with their respective baseline cases. Cases 1-4 and 2-4 achieve demand $R^2$ values of 0.9084 and 0.9248. Overall, the revised feature combination improves demand prediction and price prediction.

## 4.2 Optimization

The optimisation aims to improve the accuracy of irregular electricity price predictions and targets the feature weights, demand-related inputs, and residual correction strategies of the FTTE-LGBM model. Its objective is to minimise the gap between actual and predicted prices.

### 4.2.1 Weight test

This section shows the effect of increasing the weights assigned to extreme price-feature values within each 12-point window. Eleven weight settings from weight 1 to weight 11 are tested. Figure 9(a) and Figure 9(b) compare the predicted and actual values for electricity price and demand, respectively. Forecast error metrics for the 11 weight settings are reported in Table 10.

Table 10. Error metric for different weight

| Weight | Target | MSE | RMSE | MAE | $R^2$ |
|---:|---:|---:|---:|---:|---:|
| 1 | Price | 2442.3209 | 49.4198 | 24.3564 | 0.8237 |
| 2 | Price | 1479.0940 | 38.4590 | 22.1858 | 0.8932 |
| 3 | Price | 1220.7651 | 34.9394 | 19.4807 | 0.9119 |
| 4 | Price | 1240.9618 | 35.2273 | 18.8721 | 0.9104 |
| 5 | Price | 1245.5079 | 35.2918 | 18.4417 | 0.9101 |
| 6 | Price | 1557.2419 | 39.4619 | 20.5303 | 0.8876 |
| 7 | Price | 1669.0035 | 40.8534 | 20.6996 | 0.8795 |
| 8 | Price | 1960.8747 | 44.2818 | 22.3215 | 0.8584 |
| 9 | Price | 1823.3347 | 42.7005 | 21.6667 | 0.8684 |
| 10 | Price | 1552.3363 | 39.3997 | 20.2003 | 0.8879 |
| 11 | Price | 1497.4889 | 38.6974 | 19.9581 | 0.8919 |
| 1 | Demand | 5466.0388 | 73.9327 | 38.7769 | 0.9736 |
| 2 | Demand | 4272.9250 | 65.3676 | 37.2217 | 0.9794 |
| 3 | Demand | 3434.6403 | 58.6058 | 34.6659 | 0.9834 |
| 4 | Demand | 3045.4651 | 55.1857 | 33.1786 | 0.9853 |
| 5 | Demand | 2630.2517 | 51.2860 | 31.7953 | 0.9873 |
| 6 | Demand | 2268.3557 | 47.6273 | 30.3251 | 0.9891 |
| 7 | Demand | 2656.5414 | 51.5416 | 32.9731 | 0.9872 |
| 8 | Demand | 2661.1051 | 51.5859 | 33.8895 | 0.9872 |
| 9 | Demand | 2529.0718 | 50.2899 | 32.5340 | 0.9878 |
| 10 | Demand | 2815.9440 | 53.0655 | 33.1437 | 0.9864 |
| 11 | Demand | 2760.1911 | 52.5375 | 32.8635 | 0.9867 |

Figure 9(a) compares electricity price predictions under 11 weight settings with the actual values. All groups generally follow the actual price trend. The predictions are close to the actual values during relatively stable periods. However, clear errors remain at sharp peaks and rapid declines. All groups underestimate the initial price spike above 600 $/MWh. They also fail to fully capture the short spikes near indices 70 and 115 and the negative price trough near index 180. Differences between weight settings mainly appear during sharp fluctuations. Most prediction curves overlap in other periods. These results show that weight adjustment affects the model’s response to irregular fluctuations. However, the best weight still needs to be determined from the error metrics.

Figure 9(b) compares electricity demand predictions under 11 weight settings with the actual values. All weight groups closely follow the overall demand pattern and capture most peaks and troughs. Most prediction curves overlap during stable periods. Differences mainly appear near the deep troughs, especially around index 285. All weight groups overestimate demand at this trough, and weight 1 shows a larger deviation than the other groups. Overall, the predictions agree well with the actual demand, but errors remain during sharp declines.

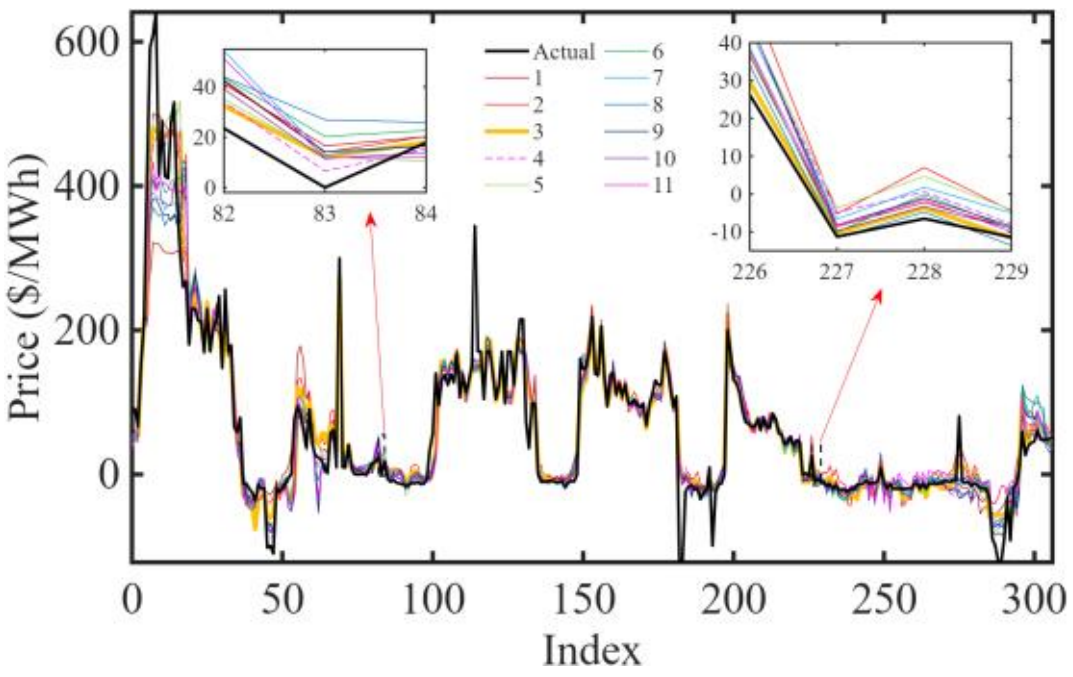

(a) Price

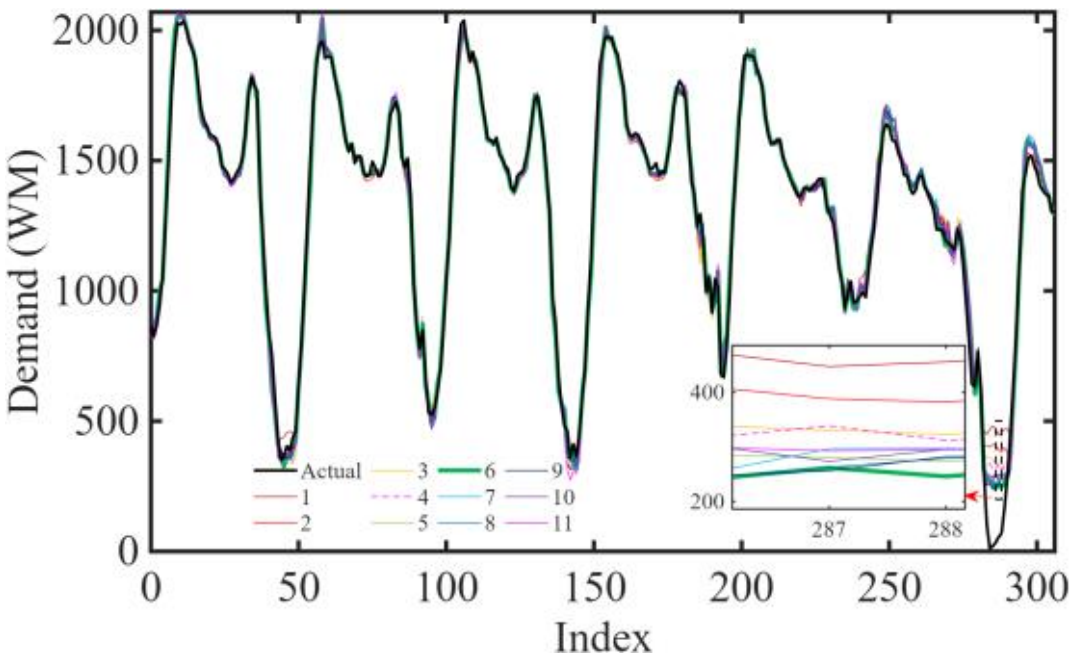

(b) Demand

Figure 9. The results of price and demand from weight 1 to weight 11

In the price error matrix(see Table 10), weight = 3 provides better control of larger errors. MSE and RMSE are more sensitive e to larger errors, and weight = 3 has lower values for both metrics. Its slightly higher $R^2$ also indicates a slightly better overall fit. In the demand error matrix, weight = 6 has the lowest MSE and RMSE, which indicates better control of larger prediction errors. It also has the lowest MAE, which indicates the smallest average absolute deviation, and the highest $R^2$, which indicates the best overall fit. Therefore, weight = 6 achieves the best demand prediction performance on the evaluated dataset.

### 4.2.2 Correlation analysis

In this section, Pearson and Spearman correlation analyses are conducted to examine the relationships of electricity actual price and actual price change with actual demand and actual demand change at time shifts from -24 to current steps. Negative shifts represent past values. The results from the Pearson and Spearman correlation analyses are shown in Table 11.

Table 11. The Pearson and Spearman correlation results

| **Target** | **Predictor** | $\rho_P$ | $t_P$ | $\rho_S$ | $t_S$ |
| --- | --- | --- | --- | --- | --- |
| Price | Demand | 0.49561 | <0.00001 | 0.51536 | <0.00001 |
| Price | Demand Lag-1 | 0.43031 | <0.00001 | 0.44679 | <0.00001 |
| Price | Demand Lag-2 | 0.34642 | <0.00001 | 0.36219 | <0.00001 |
| Price | Demand Change Lag-3 | 0.38859 | <0.00001 | 0.33985 | <0.00001 |
| Price | Demand Change Lag-4 | 0.37486 | <0.00001 | 0.33248 | <0.00001 |
| Price | Demand Change Lag-2 | 0.36664 | <0.00001 | 0.3169 | <0.00001 |
| Price | Demand Change Lag-5 | 0.34222 | <0.00001 | 0.30159 | <0.00001 |
| Price | Demand Change Lag-1 | 0.33004 | <0.00001 | 0.28025 | <0.00001 |
| Price Change | Demand_Change | 0.25057 | <0.00001 | 0.27226 | <0.00001 |
| Price | Demand Lag-3 | 0.25319 | <0.00001 | 0.27146 | <0.00001 |
| Price | Demand Change Lag-6 | 0.29908 | <0.00001 | 0.26678 | <0.00001 |
| Price | Demand Change Lag-7 | 0.24861 | <0.00001 | 0.21259 | <0.00001 |
| Price | Demand_Change | 0.25755 | <0.00001 | 0.21034 | <0.00001 |
| Price | Demand Lag-4 | 0.15431 | <0.00001 | 0.17876 | <0.00001 |
| Price Change | Demand Change Lag-21 | 0.13334 | <0.00001 | 0.1757 | <0.00001 |
| Price | Demand Change Lag-8 | 0.19283 | <0.00001 | 0.15598 | <0.00001 |
| Price Change | Demand Change Lag-1 | 0.16096 | <0.00001 | 0.15308 | <0.00001 |
| Price Change | Demand Change Lag-22 | 0.09858 | 0.0001 | 0.14851 | <0.00001 |
| Price Change | Demand Change Lag-23 | 0.0992 | 0.00009 | 0.14534 | <0.00001 |
| Price Change | Demand Lag-18 | 0.10595 | 0.00003 | 0.13749 | <0.00001 |
| Price Change | Demand Change Lag-20 | 0.09885 | 0.00009 | 0.13309 | <0.00001 |
| Price Change | Demand Lag-19 | 0.09834 | 0.0001 | 0.13298 | <0.00001 |
| Price Change | Demand Lag-17 | 0.10004 | 0.00007 | 0.1321 | <0.00001 |
| Price | Demand Change Lag-24 | 0.08988 | 0.00038 | 0.12572 | <0.00001 |
| Price Change | Demand Change Lag-19 | 0.0992 | 0.00008 | 0.11657 | <0.00001 |
| Price Change | Demand Lag-16 | 0.08802 | 0.00048 | 0.11478 | 0.00001 |
| Price | Demand Change Lag-9 | 0.142 | <0.00001 | 0.10511 | 0.00003 |
| Price Change | Demand Lag-20 | 0.07363 | 0.00357 | 0.10484 | 0.00003 |
| Price Change | Demand Change Lag-24 | 0.05374 | 0.03379 | 0.09573 | 0.00015 |
| Price Change | Demand Change Lag-2 | 0.08149 | 0.00118 | 0.09508 | 0.00015 |
| Price | Demand Change Lag-23 | 0.06615 | 0.00894 | 0.09363 | 0.00021 |
| Price | Demand Lag-5 | 0.05924 | 0.01856 | 0.09264 | 0.00023 |
| Price Change | Demand Lag-15 | 0.06444 | 0.01068 | 0.08622 | 0.00063 |
| Price Change | Demand Lag-21 | 0.04857 | 0.0549 | 0.06379 | 0.01165 |
| Price Change | Demand Lag-14 | 0.03977 | 0.11518 | 0.05871 | 0.02 |
| Price Change | Demand Change Lag-18 | 0.03216 | 0.20341 | 0.05138 | 0.04207 |
| Price Change | Demand Change Lag-3 | 0.04873 | 0.05272 | 0.04421 | 0.07884 |
| Price | Demand Change Lag-10 | 0.08162 | 0.00119 | 0.04281 | 0.0895 |
| Price | Demand Change Lag-22 | 0.02198 | 0.38526 | 0.04218 | 0.09564 |
| Price Change | Demand Lag-13 | 0.01459 | 0.56326 | 0.02912 | 0.24863 |
| Price Change | Demand Lag-22 | 0.01448 | 0.56746 | 0.01872 | 0.45969 |
| Price | Demand Lag-6 | -0.02766 | 0.27208 | 0.01733 | 0.4914 |
| Price Change | Demand Lag-12 | -0.01349 | 0.59315 | 0.0086 | 0.73323 |
| Price | Demand Lag-21 | -0.00245 | 0.92301 | 0.00197 | 0.93794 |
| Price | Demand Lag-20 | -0.02339 | 0.35523 | -0.00361 | 0.88652 |
| Price | Demand Change Lag-21 | -0.02209 | 0.38282 | -0.00526 | 0.83535 |
| Price Change | Demand Change Lag-17 | -0.02025 | 0.4231 | -0.00747 | 0.76753 |
| Price | Demand Change Lag-11 | 0.02405 | 0.34042 | -0.00854 | 0.73498 |
| Price | Demand Lag-22 | 0.00333 | 0.89542 | -0.00908 | 0.71995 |
| Price Change | Demand Lag-23 | -0.0108 | 0.66975 | -0.01773 | 0.48395 |
| Price Change | Demand Change Lag-4 | -0.03059 | 0.22432 | -0.01921 | 0.44535 |
| Price Change | Demand Lag-11 | -0.04647 | 0.06539 | -0.01957 | 0.43806 |
| Price | Demand Lag-19 | -0.05545 | 0.02827 | -0.02513 | 0.32038 |
| Price | Demand Lag-23 | -0.00218 | 0.93139 | -0.03069 | 0.22557 |
| Price | Demand Lag-7 | -0.10357 | 0.00004 | -0.04518 | 0.07284 |
| Price Change | Demand Change Lag-16 | -0.04775 | 0.05868 | -0.05088 | 0.04396 |
| Price Change | Demand Lag-10 | -0.0803 | 0.00143 | -0.05209 | 0.03878 |
| Price Change | Demand Lag-24 | -0.03646 | 0.15004 | -0.05399 | 0.03298 |
| Price | Demand Change Lag-12 | -0.02546 | 0.31302 | -0.05538 | 0.02812 |
| Price | Demand Lag-18 | -0.09843 | 0.0001 | -0.06118 | 0.01547 |
| Price | Demand Lag-24 | -0.01914 | 0.45005 | -0.06295 | 0.01289 |
| Price | Demand Change Lag-20 | -0.08171 | 0.00122 | -0.06977 | 0.00577 |
| Price Change | Demand Change Lag-5 | -0.0727 | 0.00385 | -0.08176 | 0.00115 |
| Price Change | Demand Lag-9 | -0.10915 | 0.00001 | -0.09047 | 0.00032 |
| Price | Demand Change Lag-13 | -0.07073 | 0.00504 | -0.09125 | 0.00029 |
| Price | Demand Lag-8 | -0.16658 | <0.00001 | -0.09757 | 0.0001 |
| Price Change | Demand Change Lag-14 | -0.09604 | 0.00014 | -0.09986 | 0.00007 |
| Price | Demand Lag-17 | -0.14476 | <0.00001 | -0.10061 | 0.00007 |
| Price Change | Demand Change Lag-15 | -0.09235 | 0.00025 | -0.10378 | 0.00004 |
| Price Change | Demand Change Lag-6 | -0.09596 | 0.00013 | -0.10667 | 0.00002 |
| Price Change | Demand Change Lag-13 | -0.10201 | 0.00005 | -0.11807 | <0.00001 |
| Price | Demand Change Lag-19 | -0.12592 | <0.00001 | -0.11935 | <0.00001 |
| Price Change | Demand | -0.08129 | 0.0012 | -0.12245 | <0.00001 |
| Price | Demand Change Lag-14 | -0.11343 | 0.00001 | -0.1232 | <0.00001 |
| Price Change | Demand Lag-8 | -0.14044 | <0.00001 | -0.13137 | <0.00001 |
| Price Change | Demand Change Lag-12 | -0.11178 | 0.00001 | -0.13475 | <0.00001 |
| Price | Demand Lag-9 | -0.21552 | <0.00001 | -0.13789 | <0.00001 |
| Price | Demand Lag-16 | -0.1884 | <0.00001 | -0.13847 | <0.00001 |
| Price Change | Demand Change Lag-9 | -0.11333 | 0.00001 | -0.14747 | <0.00001 |
| Price Change | Demand Change Lag-11 | -0.12866 | <0.00001 | -0.15585 | <0.00001 |
| Price Change | Demand Change Lag-7 | -0.11235 | 0.00001 | -0.15991 | <0.00001 |
| Price Change | Demand Change Lag-8 | -0.12423 | <0.00001 | -0.16233 | <0.00001 |
| Price Change | Demand Lag-7 | -0.16914 | <0.00001 | -0.16562 | <0.00001 |
| Price | Demand Change Lag-15 | -0.15453 | <0.00001 | -0.16622 | <0.00001 |
| Price | Demand Lag-10 | -0.25152 | <0.00001 | -0.16648 | <0.00001 |
| Price | Demand Lag-15 | -0.22688 | <0.00001 | -0.16891 | <0.00001 |
| Price Change | Demand Change Lag-10 | -0.13488 | <0.00001 | -0.17031 | <0.00001 |
| Price | Demand Change Lag-18 | -0.17029 | <0.00001 | -0.17042 | <0.00001 |
| Price | Demand Lag-11 | -0.27236 | <0.00001 | -0.1835 | <0.00001 |
| Price | Demand Lag-14 | -0.25496 | <0.00001 | -0.1861 | <0.00001 |
| Price | Demand Change Lag-16 | -0.17573 | <0.00001 | -0.18712 | <0.00001 |
| Price | Demand Change Lag-17 | -0.18476 | <0.00001 | -0.1914 | <0.00001 |
| Price | Demand Lag-12 | -0.27843 | <0.00001 | -0.19217 | <0.00001 |
| Price Change | Demand Lag-1 | -0.14496 | <0.00001 | -0.19344 | <0.00001 |
| Price | Demand Lag-13 | -0.2721 | <0.00001 | -0.19346 | <0.00001 |
| Price Change | Demand Lag-6 | -0.1936 | <0.00001 | -0.19889 | <0.00001 |
| Price Change | Demand Lag-2 | -0.18627 | <0.00001 | -0.23038 | <0.00001 |
| Price Change | Demand Lag-5 | -0.21174 | <0.00001 | -0.23099 | <0.00001 |
| Price Change | Demand Lag-3 | -0.20709 | <0.00001 | -0.24571 | <0.00001 |
| Price Change | Demand Lag-4 | -0.21971 | <0.00001 | -0.24809 | <0.00001 |

Table 11 shows a moderate positive association between demand and electricity price. The Pearson and Spearman coefficients for demand are 0.4956 and 0.5154, respectively. Their similar values indicate a consistent positive relationship under both measures. Demand at neighbouring time steps also exhibits positive correlations with price. These findings provide a basis for selecting demand as an input to the residual learning models.

To improve electricity price forecasting accuracy, demand was added as an input to the FTTE model under the Case 3-8 and weight3 configurations. Figure 10 shows the actual price, the predicted price with demand, and the predicted price without demand. The error metric for comparsion are shown in Table 12.

Table 12. Error metric for comparsion

| **Comparison** | **MSE** | **RMSE** | **MAE** | $\mathbf{R^2}$ |
|---|---|---|---|---|
| Predicted price without demand vs Actual price | 1220.7651 | 34.9394 | 19.4807 | 0.9119 |
| Predicted price with demand vs Actual price | 1216.4636 | 34.8778 | 19.3577 | 0.9122 |

Consistent with the correlation results, the inclusion of demand in the FTTE model improves electricity price prediction, as shown in Figure 10. The prediction curve better captures the negative price trough and reduces overestimation during the subsequent positive-price period. As shown in Table 12, the predicted price with demand reduces the MSE by approximately 0.35%, the RMSE by 0.18%, and the MAE by 0.63%, while increasing $R^2$ by approximately 0.03%. These results support the use of demand as an additional input, although substantial deviations remain at sharp peaks and deep troughs.

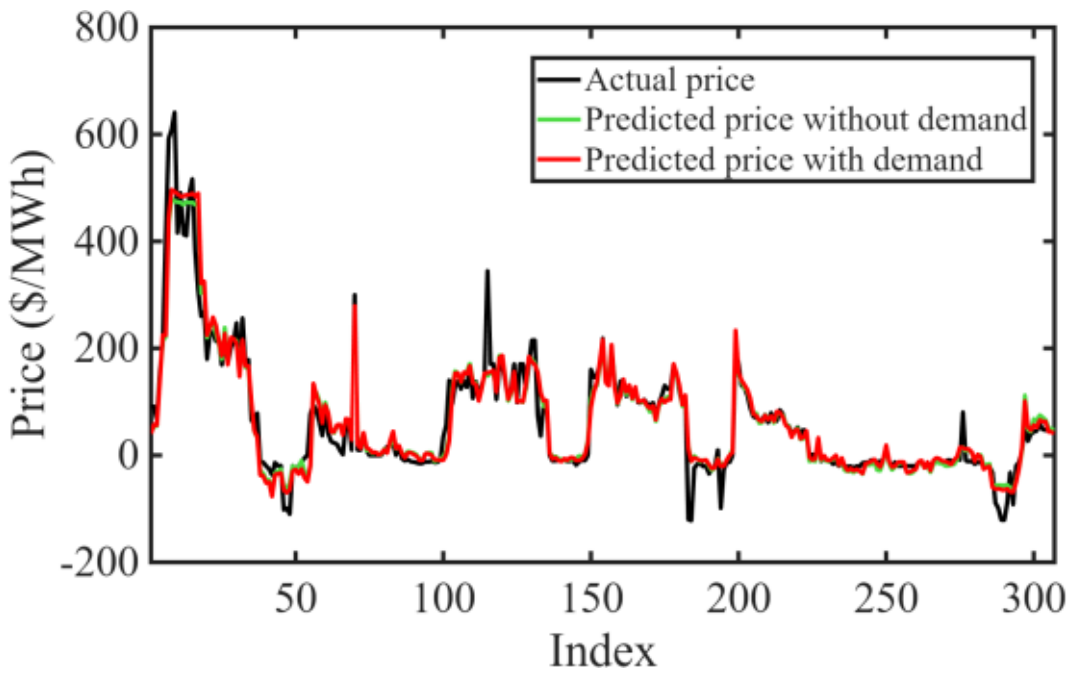

Figure 10. The predicted price with demand

### 4.2.3 Residual Learning

To further improve the accuracy of electricity price prediction, we compared four residual-correction methods on the reported evaluation subset.

(1) Constant residual correction, proportional residual correction and linear residual correction

This section evaluates constant residual correction, proportional residual correction and linear residual correction methods based on predicted electricity price states.

IQR-based method is used to determine the upper and lower electricity price bounds. These bounds are calculated using the last 20% of the test set. Each observation is assigned a binary label. The label is 0 when the actual price falls within these bounds and 1 otherwise. A Transformer classifier is used to predict the binary labels. Based on the different states, constant residual correction, proportional residual correction, and linear residual correction are applied separately to adjust the predicted prices using demand. The parameters for these correction methods are calculated using the first 80% of the test set. The IQR-based bounds are shown in Table 13. The constant, linear, and proportional correction parameters are shown in Table 14.

Table 13. The IQR-based bounds

| Name | Value | Name | Value |
| --- | --- | --- | --- |
| $q_1$ | -20 | $q_{\text{low}}$ | -49.9625 |
| $q_3$ | -0.0250 | $q_{up}$ | 29.9375 |
| IQR | 19.9750 | Number of outliers | 17 |

Table 14. Parameters for residual correction

| State | $c_{\text{const},\hat{s}_t}$ | $k_{\text{prop},\hat{s}_t}$ | $k_{\text{lin},\hat{s}_t}$ | $c_{\text{lin},\hat{s}_t}$ |
| --- | --- | --- | --- | --- |
| 0 | 10.5433 | -13.624092 | -0.4511 | -5.6779 |
| 1 | 27.2524 | 0.0278 | -0.9847 | 2.5934 |

Figure 11 compares the actual and Transformer-predicted electricity price states for the training and test sets. The predicted states generally agree well with the actual states, accurately capturing the main low- and high-price periods. However, some minor deviations occur near state transitions, including slight delays and brief misclassifications. Overall, the Transformer demonstrates good state-recognition performance, although rapid transitions remain challenging.

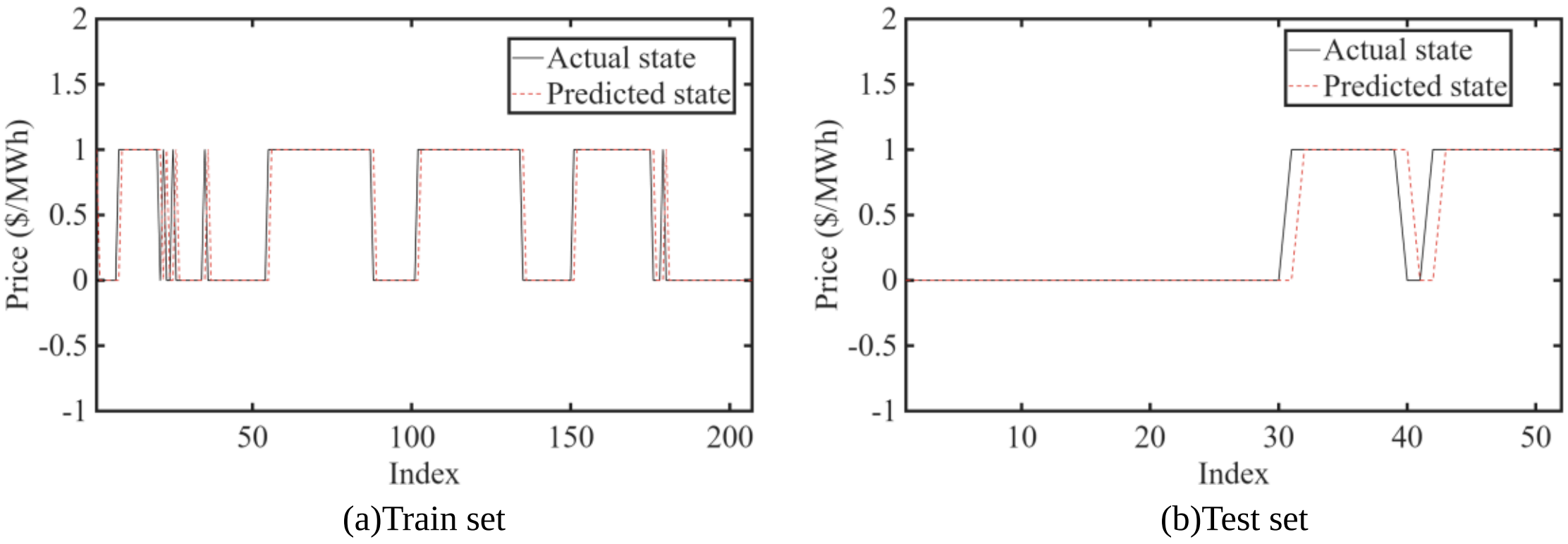

(a)Train set

(b)Test set

Figure 11. The Predicted State

Figure 12 compares the actual electricity price with four prediction results. These results include the original prediction and the predictions corrected by the constant residual correction, proportional residual correction, and linear residual correction methods. Overall, all methods capture the general trend of the actual price. The linear correction produces a relatively smooth curve. The proportional correction gives higher predictions during periods with large fluctuations. The constant correction is more conservative. However, all methods fail to fully capture some price peaks and valleys. This shows that residual correction can reduce some systematic errors, but it has limited ability to correct sudden price fluctuations.

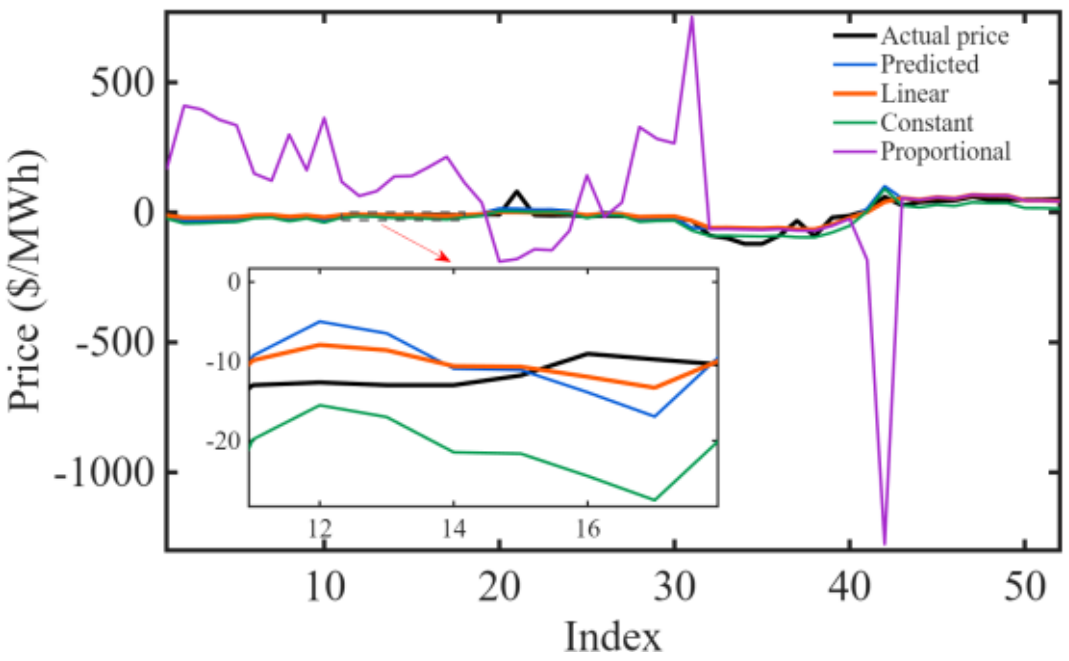

Figure 12. The corrected electricity price forecasts

Table 15 compares the performance of the original demand-based prediction with that of the three residual correction methods. Compared with the predicted price with demand, linear residual correction improves the prediction performance. The MSE decreases from 450.7404 to 432.5843, which is a reduction of approximately 4.03%. The RMSE decreases from 21.2306 to 20.7987, which is a reduction of approximately 2.03%. The MAE decreases from 15.0255 to 12.5672, which is a reduction of approximately 16.36%. Meanwhile, $R^2$ increases from 0.7641 to 0.7736, which is an improvement of approximately 1.24%. On this evaluation subset, linear residual correction yields lower errors than the uncorrected demand-based forecast.

Table 15. Error metric for corrected predict with demand

| Comparison | MSE | RMSE | MAE | $R^2$ |
| --- | --- | --- | --- | --- |
| Predicted price with demand vs Actual price | 450.7404 | 21.2306 | 15.0255 | 0.7641 |
| Constant residual correction | 552.8111 | 23.5119 | 17.3923 | 0.7107 |
| Proportional residual correction | 78318.2599 | 279.854 | 168.4359 | -39.9895 |
| Linear residual correction | 432.5843 | 20.7987 | 12.5672 | 0.7736 |

(2) Machine learning-based residual correction

This section shows machine learning-based residual correction results. Four machine learning models, CatBoost, LGBM, Random Forest, and XGBoost, are then used to predict the residuals of the initial electricity price forecasts. The actual demand is the model input. The final price forecast is obtained by adding the predicted residual to the initial forecast. The corrected electricity price forecasts obtained with the four models are compared in Figure 13, and their error metrics are reported in Table 16.

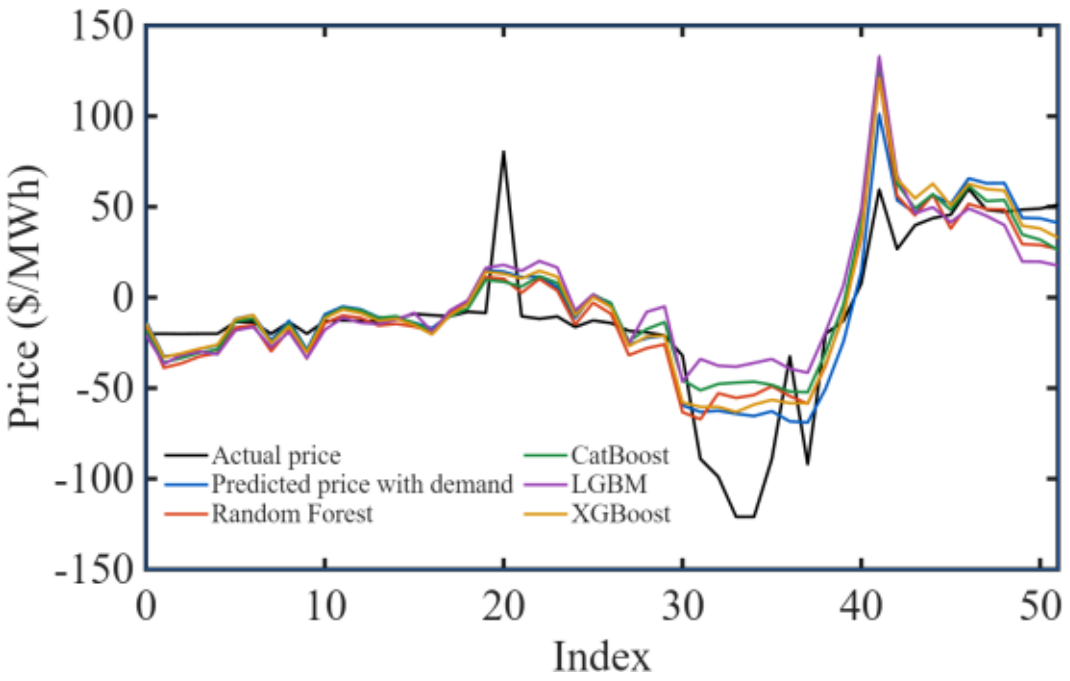

Figure 13. The corrected price with RL

Table 16. Error metric the corrected price with RL

| Comparison | MSE | RMSE | MAE | $R^2$ |
| --- | --- | --- | --- | --- |
| Predicted price with demand vs Actual price | 450.7404 | 21.2306 | 15.0255 | 0.7641 |
| Random Forest corrected price vs Actual price | 593.6321 | 24.3646 | 16.8300 | 0.6893 |
| CatBoost corrected price vs Actual price | 681.9765 | 26.1147 | 17.2594 | 0.6431 |
| LGBM corrected price vs Actual price | 916.6062 | 30.2755 | 20.5018 | 0.5203 |
| XGBoost corrected price vs Actual price | 549.4536 | 23.4404 | 16.4118 | 0.7124 |

Figure 13 shows that the corrected forecasts generally follow the overall price trend but fail to capture several sharp fluctuations. They underestimate the positive peak near index 20 and the depth of the negative trough around indices 32–35. They also overestimate the positive peak near index 41. Table 16 shows that the initial forecast with demand achieves the lowest

MSE, RMSE, and MAE and the highest $R^2$. All four residual correction models increase the prediction errors. Among these models, XGBoost achieves the lowest RMSE and MAE, at 23.4404 and 16.4118, respectively, and the highest $R^2$, at 0.7124. Random Forest ranks second, followed by CatBoost, while LGBM produces the largest errors. These results indicate that residual correction using demand as the input does not improve the initial electricity price forecasts in this experiment.

# 5 Conclusion

This study develops an FTTE-LGBM-RL model for irregular electricity price forecasting. The main findings are as follows:

1.Feature layer selection and combination affect prediction performance. Using original and enhanced features as inputs to FTTE, together with original, enhanced, and extracted features as inputs to LGBM, improves forecasting accuracy.

2. Irregular electricity prices are more difficult to predict than regular prices. Nevertheless, the FTTE-LGBM model improves predictions over local intervals of the irregular dataset.

3. Feature weighting further improves prediction performance. A weight of 3 achieves the best electricity price forecasting performance, with the lowest MSE and RMSE and the highest $R^2$, whereas weight 5 achieves the lowest MAE (18.4417, compared with 19.4807 ). A weight of 6 achieves the best demand forecasting performance, with the lowest MSE, RMSE, and MAE and the highest $R^2$.

4. Linear residual correction improves the electricity price forecasts that incorporate demand. Compared with these forecasts before correction, MSE, RMSE, and MAE decrease by approximately 4.03%, 2.03%, and 16.36%, respectively, while $R^2$ increases by approximately 1.24%. Linear residual correction combines IQR-based state identification, Transformer state prediction, and initial forecasts that incorporate demand information. Its slope and intercept address proportional and additive residual components within each predicted state, which provides greater flexibility than constant or proportional correction. This combination may explain its superior performance in this study while retaining a simple and interpretable correction structure.

5. The forecasts obtained through machine learning-based residual correction capture the

overall price trend but fail to reproduce several sharp fluctuations. All four residual correction models perform worse than the initial electricity price forecasts that incorporate demand.

Despite these findings, this study has several limitations. The experiments are based solely on data from the South Australian electricity market, and the generalizability of the proposed model to other electricity markets and over longer periods requires further evaluation. In addition, linear residual correction remains limited in its ability to capture sharp price fluctuations.

Future work will use datasets that span longer periods and cover multiple electricity markets to assess the robustness and generalizability of the proposed model. Furthermore, adaptive feature weighting strategies that respond to changes in market conditions, as well as nonlinear residual correction methods, will be investigated to evaluate their potential to improve forecasting accuracy under different market conditions and levels of price volatility.